\documentclass[letterpaper]{article} %

\usepackage{aaai2027}

\usepackage[hyphens]{url}  %
\usepackage{graphicx} %
\usepackage{natbib}  %
\usepackage{caption} %
\usepackage{algorithm}
\usepackage{algorithmic}

\usepackage{newfloat}
\usepackage{listings}
\DeclareCaptionStyle{ruled}{labelfont=normalfont,labelsep=colon,strut=off} %
\floatstyle{ruled}
\newfloat{listing}{tb}{lst}{}
\floatname{listing}{Listing}
\usepackage{booktabs}
\usepackage{multirow}
\nocopyright

\usepackage{xspace}
\usepackage{lineno} %
\usepackage{amsthm}
\usepackage{amssymb}
\usepackage{mathtools}
\usepackage{thm-restate}
\usepackage{enumitem}
\usepackage{tikz}
\usetikzlibrary{arrows.meta,positioning}

\usepackage{microtype}

\newcommand{\EL}{\ensuremath{{\cal E\!\!\:L}}\xspace}
\newcommand{\ELI}{\ensuremath{{\cal E\!\!\:LI}}\xspace}
\newcommand{\ALC}{\ensuremath{{\cal ALC}}\xspace}
\newcommand{\ALCQI}{\ensuremath{{\cal ALCQI}}\xspace}
\newcommand{\mn}[1]{\ensuremath{\mathsf{#1}}}
\newcommand{\NC}{\ensuremath{{\sf N_C}}\xspace}
\newcommand{\NR}{\ensuremath{{\sf N_R}}\xspace}
\newcommand{\Fmc}{\ensuremath{\mathcal{F}}\xspace}
\newcommand{\Imc}{\ensuremath{\mathcal{I}}\xspace}
\newcommand{\Jmc}{\ensuremath{\mathcal{J}}\xspace}
\newcommand{\Kmc}{\ensuremath{\mathcal{K}}\xspace}
\newcommand{\Lmc}{\ensuremath{\mathcal{L}}\xspace}
\newcommand{\Omc}{\ensuremath{\mathcal{O}}\xspace}
\newcommand{\Csf}{\ensuremath{\mathsf{C}}\xspace}

\makeatletter
\newcommand{\bigsqcap}{\mathop{\mathpalette\big@sqcap\relax}\displaylimits}
\newcommand{\big@sqcap}[2]{%
  \vcenter{\hbox{\raisebox{0.32ex}{\scalebox{1.44}{$#1\sqcap$}}}}%
}
\makeatother

\newcommand{\frontier}[2]{\ensuremath{\mathsf{Frontier}_{#1}(#2)}\xspace}
\newcommand{\dual}[2]{\ensuremath{\mathsf{Dual}_{#1}(#2)}\xspace}
\newcommand{\subconcepts}[1]{\ensuremath{\mathsf{sub}(#1)}\xspace}

\newcommand{\rd}[1]{\ensuremath{\mathsf{rd}(#1)}\xspace}

\newcommand{\sig}[1]{\ensuremath{\mathsf{sig}(#1)}\xspace}

\newtheorem{definition}{Definition}

\newtheorem{lemma}[definition]{Lemma}
\newtheorem{proposition}[definition]{Proposition}
\newtheorem{example}[definition]{Example}
\newtheorem{remark}[definition]{Remark}

\title{Finite Characterizability of \EL and \ELI Ontologies}

\author {
  Maurice Funk\textsuperscript{\rm 1,\rm 2},
  Simon Hosemann\textsuperscript{\rm 1},
  Carsten Lutz\textsuperscript{\rm 1,\rm 2}
}
\affiliations {
  \textsuperscript{\rm 1}Leipzig University\\
  \textsuperscript{\rm 2}Center for Scalable Data Analytics and Artificial Intelligence (ScaDS.AI)\\
  maurice.funk@uni-leipzig.de, simon.hosemann@uni-leipzig.de, carsten.lutz@uni-leipzig.de
}

\begin{document}

\maketitle

\begin{abstract}
  We study finite characterizations of ontologies formulated in the description
  logics \EL and \ELI in terms of positive and negative examples. We consider
  examples in the form of finite interpretations and finite pointed
  interpretations, the latter exhibiting greater expressive power. We show that
  every non-tautological \ELI concept inclusion or equivalence can be
  characterized by a finite set of pointed examples, while \EL inclusions and
  acyclic \EL equivalences can even be characterized by a finite set of
  non-pointed examples. By contrast, finite characterizations of ontologies need
  not exist, even in \EL and for pointed examples. This leads us to consider the
  class of left-atomic ontologies, in which only concept names may appear on the
  left side of concept inclusions and equivalences. For \EL ontologies of this
  form, finite characterizations by pointed examples are recovered. This is not
  true for \ELI, unless concept equivalences are disallowed. In the cases that
  admit finite characterizations, we also establish bounds on their size and
  analyze the shape of the required examples.
\end{abstract}

\section{Introduction}

The goal of a logical synthesis problem is to construct a logical artifact, such
as a formula, from a finite set of positive and negative
examples~\cite{zloofQueryExample1975, martinsReverseEngineeringDatabase2019,
cropperInductiveLogicProgramming2022, pnueliSynthesisReactiveModule1989}. In
knowledge representation, such synthesis problems have been studied for
description logic (DL)
concepts~\cite{ml/LehmannH10, ijcai/FunkJLPW19, ijcai/FunkJL21} and
ontologies~\cite{kr/FunkGL25, kr/HosemannJLR25, kr/GrosserL26}, as well as for
queries~\cite{gutierrez-basultoReverseEngineeringQueries2018,
jungLogicalSeparabilityLabeled2022}, often under the name of `fitting problems'.
A primary motivation for this line of research is to assist knowledge engineers
in constructing desired artifacts. However, a given set of examples typically
admits many non-equivalent fitting artifacts. This raises the question of which
artifacts can be uniquely determined, up to equivalence, by a suitable finite
set of examples. Such a set is called a \emph{finite characterization} of the
artifact. Finite characterizations can also be useful beyond synthesis. For
example, computing a finite characterization for a manually constructed logical
artifact can help users understand the consequences of their modeling choices.
Moreover, the existence of finite characterizations is intimately connected to
Angluin's model of exact learning~\cite{tods/CateD22, ijcai/CateKO24}. In
particular, the existence of finite characterizations is a necessary condition
for exact learnability using only membership queries.

In this article, we study finite characterizations of ontologies formulated in
the description logics $\EL$ and $\ELI$ and their main constituents, concept
inclusions and equivalences. Examples take the form of finite interpretations or
finite pointed interpretations. In the former, concept inclusions and
equivalences are evaluated globally over the entire interpretation, whereas in
the latter they are evaluated only locally at a distinguished point. We
determine when finite characterizations exist, provide methods for constructing
them, analyze their size, and identify when tree-shaped examples suffice.

A subtlety concerns the class of candidate artifacts relative to which a finite
characterization is defined. For example, characterizing a concept inclusion
relative to %
concept inclusions is a weaker requirement than characterizing it relative to
concept equivalences. This is because every concept inclusion $C \sqsubseteq D$
can be expressed equivalently as the concept equivalence $C \equiv C \sqcap D$.
Unless stated otherwise, we consider finite characterizations relative to the
same class as the characterized artifact. For example, a concept inclusion is
characterized relative to %
concept inclusions.

We next summarize the main results of this article, beginning with concept
inclusions and equivalences. Our first observation is that, under the mild
assumption that the signature contains at least one role name, tautological
concept inclusions and equivalences are not finitely characterizable,
irrespective of the form of examples used. We therefore tacitly exclude
tautologies from the remainder of this overview.

For pointed examples, we obtain a strong positive result: every $\EL$ and $\ELI$
concept inclusion and equivalence is finitely characterizable by pointed tree
examples, and such a characterization can be computed in polynomial time. For
non-pointed examples, the picture is more nuanced. Every $\EL$ concept inclusion
is finitely characterizable, and a finite characterization can be computed in
double-exponential time. However, we also prove that this result extends neither
to $\EL$ concept equivalences nor to $\ELI$ concept inclusions, for which finite
(non-pointed) characterizations need not exist.

We then turn to semantically acyclic $\EL$ concept inclusions and equivalences,
a notion we make precise later. We show that every semantically acyclic $\EL$
concept equivalence admits a characterization by non-pointed tree examples that
can be computed in polynomial time. Moreover, this characterization is relative
to all %
$\EL$ concept equivalences, rather than only the semantically acyclic ones.
Whether this result extends to $\ELI$ remains open.

We then consider ontologies. In the unrestricted case, the situation is bleak:
even simple ontologies such as $\{ A \sqsubseteq \exists r . \top \}$ are not
finitely characterizable, irrespective of the form of examples used. This does
not contradict the finite characterizability of concept inclusions, as we now
seek to characterize relative to %
ontologies rather than %
concept inclusions.

We then turn to left-atomic ontologies, in which the left-hand side of every
concept inclusion and equivalence is required to be a concept name. Many
well-known ontologies, including the Gene Ontology and large parts of
\textsc{Snomed CT}, are left-atomic. We prove that finite characterizations
still cannot be obtained using non-pointed examples. In contrast, every
left-atomic $\EL$ ontology is finitely characterizable by pointed tree examples,
relative to %
left-atomic $\EL$ ontologies. The size of the resulting characterizations is
non-elementary in the role depth, and we show that this is unavoidable even for
(syntactically) acyclic left-atomic $\EL$ ontologies. Moreover, the positive
result does not extend to $\ELI$, where finite characterizability fails even for
acyclic left-atomic $\ELI$ ontologies.

The negative results for left-atomic ontologies, including the lower bounds on
their size, rely crucially on concept equivalences. This motivates us to further
study primitive ontologies, that is, left-atomic ontologies that contain concept
inclusions but no concept equivalences. We prove that every primitive ontology
formulated in $\EL$ or $\ELI$ is finitely characterizable by pointed examples,
and such a characterization can be computed in single-exponential time. This
bound cannot be improved already in the \EL case, as an exponential number of
negative examples may be required for primitive $\EL$ ontologies. Finally, we
show that finite characterizations of $\EL$ ontologies that are both primitive
and acyclic can be computed in polynomial time.

The results are summarized in Tables~\ref{tab:CIsandCEs}
and~\ref{tab:ontologies}. Taken together, they demonstrate clear advantages of
pointed examples over their non-pointed counterparts. In several important
cases, finite characterizations based on non-pointed examples either do not
exist or may be prohibitively large, whereas pointed examples are not subject to
these limitations. Full proofs are provided in the appendix.

To provide evidence for the practical relevance of the ontology classes
considered, we conducted an exploratory analysis of the ontologies linked from
the Open Biological and Biomedical Ontology (OBO) Foundry website
(\url{https://obofoundry.org/}). Of 290 linked OWL files\footnote{Retrieved on
2026-04-24.}, 243 were successfully retrieved and parsed. A syntactic check
showed that in 176 ontologies (72\%), the `subClassOf' and `equivalentClass'
axioms are left-atomic, in 96 (40\%) left-atomic and acyclic, in 79 (33\%)
primitive, and in 64 (26\%) primitive and acyclic. As a notable example, the
basic version \emph{go-basic} of the Gene Ontology\footnote{See
\url{https://geneontology.org/docs/download-ontology/}.} is, apart from five
role axioms, an $\EL$ ontology that is both primitive and acyclic.

\begin{table}[t]
  \centering
  \setlength{\tabcolsep}{0.9mm}
  \begin{tabular}{@{}lccc@{}}
    \toprule
    & Pointed & \multicolumn{2}{c}{Non-pointed} \\
    \cmidrule(lr){2-2}\cmidrule(lr){3-4}
    Logical object         & $\EL$ and $\ELI$ & $\EL$             & $\ELI$ \\
    \midrule
    Tautology              & no               & no                & no     \\
    Concept equivalence    & polynomial       & no                & no     \\
    Concept inclusion      & polynomial       & 2-exponential$^*$ & no     \\
    Semantically acyclic in-
    & \multirow{2}{*}{polynomial}
    & \multirow{2}{*}{polynomial}
    & \multirow{2}{*}{open} \\
    clusion or equivalence &                  &                   &        \\
    \bottomrule
  \end{tabular}
  \caption{Finite characterizability and size of finite characterizations for
  concept inclusions and equivalences. An asterisk marks an upper bound without
  a matching lower bound.}
  \label{tab:CIsandCEs}
\end{table}

\begin{table}[t]
  \centering
  \begin{tabular}{@{}lcc@{}}
    \toprule
    Ontology class          & $\EL$          & $\ELI$          \\
    \midrule
    All ontologies          & no             & no              \\
    \addlinespace
    Left-atomic             & non-elementary & no              \\
    Acyclic and left-atomic & non-elementary & no              \\
    Primitive               & exponential    & exponential     \\
    Acyclic and primitive   & polynomial     & exponential$^*$ \\
    \bottomrule
  \end{tabular}
  \caption{Finite characterizability and size of finite characterizations for
  ontologies by pointed examples. An asterisk marks an upper bound without a
  matching lower bound.}
  \label{tab:ontologies}
\end{table}

\subsection*{Related Work}
Finite characterizations have been studied for a variety of formalisms, such as
conjunctive queries~\cite{tods/CateD22}, temporal logic
formulas~\cite{kr/FortinKRSWZ22, cate2026characterizingltlformulasexamples},
schema mappings~\cite{tods/AlexeCKT11}, and modal logic
formulas~\cite{tocl/CateK24}.

Closest to our work is recent research on finite characterizability of
description logic concepts. Finite characterizability of $\EL$ and $\ELI$
concepts under DL-Lite ontologies by ABox examples is investigated
in~\cite{funkFrontiersExactLearning2022}. A systematic account of the fragments
of $\ALCQI$ in which concepts admit finite characterizations by finite
interpretations, both without background ontologies and relative to DL-Lite
ontologies, is provided in~\cite{ijcai/CateKO24}. In contrast to these works, we
study finite characterizations of $\EL$ and $\ELI$ ontologies, concept
inclusions, and concept equivalences, rather than of concepts. For a concept
inclusion or equivalence, the additional challenge is that both concepts in it
must be considered jointly, by the same set of examples. Likewise, for an
ontology, all concept inclusions and equivalences in it must be considered
jointly. Moreover, concept inclusions and equivalences must be satisfied at
every element of an interpretation, not only at a specific one as in the case of
characterizing concepts. For negative (non-pointed) examples, it is thus not
clear at which element the violation occurs.

Related to finite characterizations are fitting and learning problems. The
fitting of $\EL$ and $\ELI$ ontologies and several classes of tuple-generating
dependencies (TGDs) to relational structures is studied
in~\cite{kr/HosemannJLR25}. Fitting ontologies to ABox examples, for $\ALC$ and
$\EL$, is investigated in~\cite{kr/FunkGL25, kr/GrosserL26}. This involves
queries as part of examples and is based on an open world semantics, and is thus
rather different from the setting studied in this article. Another related line
of work concerns the exact learnability of $\EL$ ontologies from concept
inclusion examples~\cite{konevExactLearningLightweight2018}.

\section{Preliminaries}
\label{sec: prelims}

\paragraph{Basic Notions.}
Let $\NC$ and $\NR$ be infinite sets of concept names and role names.
\emph{$\ELI$ concepts} are defined by the grammar
\(
  C,D \Coloneqq \top \mid A \mid C \sqcap D \mid \exists r.C \mid \exists r^-.C
\)
where $A \in \NC$ and $r \in \NR$. \emph{$\EL$ concepts} are obtained by the
same grammar without \emph{inverse roles} $r^-$. We write $\exists r^n. C$ for
the $n$-fold nesting $\exists r . \cdots \exists r . C$, where
$\exists r^0. C \coloneq C$. With $\subconcepts{C}$ we denote the set of
\emph{subconcepts} of a concept $C$ and $\rd{C}$ denotes its \emph{role depth},
that is, the nesting depth of expressions $\exists r . D$ and $\exists r^- . D$.
Let $\Lmc \in \{\EL, \ELI\}$. \Lmc \emph{concept inclusions} and \emph{concept
equivalences} take the form $C \sqsubseteq D$ and $C \equiv D$, respectively,
where $C$ and $D$ are \Lmc concepts. An \emph{\Lmc ontology} \Omc is a finite
set of \Lmc concept inclusions and equivalences. We say that an ontology \Omc is
\emph{left-atomic} if the left side of every concept inclusion and equivalence
in \Omc is a concept name.

The semantics of concepts and ontologies is defined in terms of
\emph{interpretations} $\Imc = (\Delta^\Imc, \cdot^\Imc)$, where
$\Delta^\Imc \neq \emptyset$ is the domain of $\Imc$ and $\cdot^\Imc$ assigns a
set $A^\Imc \subseteq \Delta^\Imc$ to every $A \in \NC$ and a binary relation
$r^\Imc \subseteq \Delta^\Imc \times \Delta^\Imc$ to every $r \in \NR$. The
\emph{extension} $C^\Imc$ of a concept $C$ is then defined inductively:
$\top^\Imc = \Delta^\Imc$, $(C \sqcap D)^\Imc = C^\Imc \cap D^\Imc$, $(\exists
r.C)^\Imc = \{d \in \Delta^\Imc \mid \exists e \in C^\Imc \text{ with } (d, e)
\in r^\Imc \}$, and $(\exists r^-.C)^\Imc = \{d \in \Delta^\Imc \mid \exists e
\in C^\Imc \text{ with } (e, d) \in r^\Imc\}$, see also~\cite{DLintroduction}.
An interpretation $\Imc$ \emph{satisfies}, or \emph{is a model of}, a concept
inclusion $C \sqsubseteq D$ if $C^\Imc \subseteq D^\Imc$, and a concept
equivalence $C \equiv D$ if $C^\Imc = D^\Imc$. We denote this by
$\Imc \models C \sqsubseteq D$ and $\Imc \models C \equiv D$. Moreover, $\Imc$
is a \emph{model} of an ontology $\Omc$ if it satisfies all concept inclusions
and equivalences in it, denoted $\Imc \models \Omc$.

Let $\alpha$ be a concept inclusion or equivalence, or an ontology. We say that
$\alpha$ is a \emph{consequence} of an ontology $\Omc$, written
$\Omc \models \alpha$, if every model of $\Omc$ is also a model of $\alpha$.
Ontologies \Omc and $\Omc'$ are \emph{equivalent} if $\Omc \models \Omc'$ and
$\Omc' \models \Omc$. For $\Omc = \emptyset$, we may write $\models \alpha$ in
place of $\Omc \models \alpha$ and we call $\alpha$ a \emph{tautology}. For
$\Omc = \{ C \sqsubseteq D\}$, we may write $C \sqsubseteq D \models \alpha$ in
place of $\Omc \models \alpha$.

A \emph{signature} is a set of concept and role names. For any syntactic object
$\alpha$ such as a concept inclusion or an ontology, we use $\sig{\alpha}$ to
denote the set of concept and role names used in~$\alpha$ and $\Vert\alpha\Vert$
to denote the length of a suitable representation of $\alpha$ as a word.

\paragraph{Fittings and Finite Characterizations.}
A \emph{pointed interpretation} is a pair $(\Imc, a)$ where $\Imc$ is an
interpretation and $a \in \Delta^\Imc$. An interpretation is \emph{finite} if
$\Delta^\Imc$ is finite and $\cdot^\Imc$ assigns a non-empty extension to only
finitely many concept and role names. An interpretation $\Imc$ is a \emph{tree}
if the undirected graph
$(\Delta^\Imc, \{\{u,v\} \mid (u,v) \in \bigcup_{r \in \NR} r^\Imc \})$ is a
tree. A pointed interpretation $(\Imc,a)$ is a \emph{tree} if $\Imc$ is a tree.
A \emph{non-pointed example} is a finite interpretation, and a \emph{pointed
example} is a finite pointed interpretation. When it is not important whether an
example is pointed or non-pointed, we simply speak of an example. For a pointed
interpretation $(\Imc,a)$ and an ontology $\Omc$, we write
$(\Imc,a) \models^p \Omc$ if $a \in C^\Imc$ implies $a \in D^\Imc$ for all
concept inclusions $C \sqsubseteq D \in \Omc$, and $a \in C^\Imc$ iff
$a \in D^\Imc$ for all concept equivalences $C \equiv D \in \Omc$. Additionally,
we write $\Omc \models^p C \sqsubseteq D$ if, for every pointed interpretation
$(\Imc,a)$, $(\Imc,a) \models^p \Omc$ implies
$(\Imc,a) \models^p C \sqsubseteq D$. A \emph{collection of examples} is a pair
$(P,N)$ with $P$ and $N$ finite sets of positive and negative examples,
respectively. When all examples in $(P,N)$ are non-pointed, then an ontology
$\Omc$ \emph{fits} $P$ if $e \models \Omc$ for all $e \in P$, it \emph{fits} $N$
if $e \not\models \Omc$ for all $e \in N$, and it \emph{fits} $(P,N)$ if it fits
both $P$ and $N$. For pointed examples, these notions are defined analogously,
but with ``$\models^p$'' in place of ``$\models$''.

\begin{example}
  \label{exmp:pointednotinvariant}
  Fitting pointed examples is not invariant under logical equivalence. Consider
  the collection of pointed examples $(\{(\Imc,a_1)\}, \emptyset)$ with $\Imc$
  as depicted below:
  \begin{center}
    \begin{tikzpicture}
      \node[label=left:$A$] (a1) at (0, 0) {$a_1$}; \node[right = of a1,
      label=right:$A$] (a2) {$a_2$}; \draw[thick,-latex] (a1) to node[above, pos=0.47] {$r$} (a2);
    \end{tikzpicture}
  \end{center}
  While the concept inclusions $A \sqsubseteq \exists r.A$ and
  $A \sqsubseteq \exists r.(A \sqcap \exists r.A)$ are equivalent, the former
  fits $(\{(\Imc,a_1)\}, \emptyset)$, but the latter does not.
\end{example}

Also observe that if an ontology $\Omc$ fits $(P, N)$, then this does not imply
that every $\alpha \in \Omc$ fits $(P, N)$. In fact, $\Omc$ fits $(P,N)$ if and
only if every $\alpha\in\Omc$ fits $P$ and for every $e \in N$, there is an
$\alpha \in \Omc$ such that $\alpha$ fits $(P,\{e\})$.

\begin{definition}[Finite Characterizability]
  \label{def:main}
  Let $\Csf$ be a class of ontologies. A collection $(P, N)$ of pointed or
  non-pointed examples is a \emph{characterization of an ontology $\Omc$
  w.r.t.~$\Csf$} if $\Omc$ fits $(P, N)$ and every ontology $\Omc' \in \Csf$
  with $\sig{\Omc'} \subseteq \sig{\Omc}$ that fits $(P, N)$ is equivalent to
  $\Omc$. An ontology $\Omc$ is \emph{finitely characterizable w.r.t.~$\Csf$ by
  non-pointed examples} if there exists a characterization of \Omc w.r.t.~\Csf
  that consists of non-pointed examples, and likewise for pointed examples.
\end{definition}
We also apply the terminology introduced in Definition~\ref{def:main} to concept
inclusions and equivalences, treating each as a singleton ontology. When we say
that every ontology from a class of ontologies \Csf is finitely characterizable
w.r.t.~\Csf, we usually omit the `w.r.t.~\Csf' qualifier, and likewise for
concept inclusions and equivalences. We remark that the condition
$\sig{\Omc'} \subseteq \sig{\Omc}$ in Definition~\ref{def:main} aligns with many
ontology learning scenarios where the signature of the target ontology is
assumed to be known and fixed in advance. This restriction makes finite
characterizations more likely to exist, since otherwise one can often construct
non-equivalent fitting ontologies that use additional symbols.
\tikzset{every picture/.style={node distance = 0.8cm}}
\begin{example}
  Consider the ontology $\Omc = \{A \sqsubseteq \exists r. A\}$ and the
  collection of pointed examples $(P, N)$, where
  $P = \{(\Imc, a_1), (\Jmc, b_1)\}$ and $N = \{(\Kmc,c_1)\}$ with $\Imc$,
  $\Jmc$, and $\Kmc$ as depicted below:
  \begin{center}
    \begin{tikzpicture}[baseline=(a1.center)]
      \node at (-1, -0.5) {$\Imc$};
      \node[label=right:$A$] (a1) at (0, 0) {$a_1$};
      \node[below = of a1, label=right:$A$] (a2) {$a_2$};
      \draw[thick,-latex] (a1) to node[right, pos=0.45] {$r$} (a2);
    \end{tikzpicture} \qquad
    \begin{tikzpicture}[baseline=(a1.center)]
      \node at (-1, -0.5) {$\Jmc$};
      \node[] (a1) at (0, 0) {$b_1$};
      \node[below = of a1, label=right:$A$] (a2) {$b_2$};
      \draw[thick,-latex] (a1) to node[right, pos=0.45] {$r$} (a2);
    \end{tikzpicture} \qquad
    \begin{tikzpicture}[baseline=(a1.center)]
      \node at (-1, -0.5) {$\Kmc$};
      \node[label=right:$A$] (a1) at (0, 0) {$c_1$};
      \node[below = of a1] (a2) {$c_2$};
      \draw[thick,-latex] (a1) to node[right, pos=0.45] {$r$} (a2);
    \end{tikzpicture}
  \end{center}
  Then $(P, N)$ is a finite characterization of $\Omc$ w.r.t.\ left-atomic $\EL$
  ontologies. Observe that every example is necessary. If $(\Imc,a_1)$ is
  dropped, then $\{A \sqsubseteq \exists r.\exists r.\top\}$ also fits. If
  $(\Jmc,b_1)$ is dropped, then $\{A \equiv \exists r.A\}$ also fits. Finally,
  if the negative example $(\Kmc,c_1)$ is dropped, then
  $\{A \sqsubseteq \exists r.\top\}$ also fits.

\end{example}
Note that a finite characterization of an \EL ontology \Omc w.r.t.\ \ELI
ontologies is also a finite characterization of \Omc w.r.t.\ \EL ontologies. We
shall thus often prove positive results only for \ELI and negative results only
for \EL. In addition, we will often make use of the following.
\begin{remark}
  \label{rem:CIsvsCEs}
  Every concept inclusion $C \sqsubseteq D$ is equivalent to the concept
  equivalence $C \equiv C \sqcap D$. Moreover, for every pointed example~$e$, we
  have $e \models^p C \sqsubseteq D$ if and only if
  $e \models^p C \equiv C \sqcap D$. A concept inclusion $C \sqsubseteq D$ can
  be viewed as the singleton ontology $\{ C \sqsubseteq D \}$.
\end{remark}
We next observe that the expressive power of pointed examples is at least as
high as that of non-pointed examples.

\begin{restatable}{lemma}{nonpointedtopointed}
  \label{lem:nonpointed2pointed}
  Let \Csf be a class of ontologies. If an ontology \Omc is finitely
  characterizable w.r.t.~\Csf by a collection of non-pointed examples $(P,N)$,
  then $\Omc$ is finitely characterizable w.r.t.~\Csf by a collection of pointed
  examples $(P',N')$. Moreover, given $(P,N)$ and \Omc we can compute $(P',N')$
  in polynomial time.
\end{restatable}
\begin{proof}[Proof sketch]
  Let $(P, N)$ be a finite collection of non-pointed examples that characterizes
  $\Omc$ w.r.t.~\Csf. Set
  $ P' = \bigcup_{\Imc\in P}\{(\Imc,a) \mid a\in\Delta^\Imc\}$ and $N' =
  \bigcup_{\Jmc\in N} \{(\Jmc,b) \mid b\in \Delta^\Jmc, (\Jmc,b)\not\models^p
  \Omc \}$. Clearly, $(P',N')$ can be constructed in polynomial time, and $\Omc$
  fits $(P',N')$. Moreover, every ontology that fits $(P',N')$ also fits
  $(P,N)$: the pointed positive examples enforce satisfaction at every element
  of each interpretation in $P$, while each interpretation in $N$ contributes at
  least one point at which the ontology is violated. Since $(P,N)$ characterizes
  $\Omc$, it follows that $(P',N')$ does as well.
\end{proof}

The converse of Lemma~\ref{lem:nonpointed2pointed} does not hold. %

\begin{example}\label{exmp: converse fails}
  Consider the $\EL$ concept equivalence $A \equiv \exists r.A$ and the
  interpretations $\Imc$, $\Jmc$, and $\Kmc$ as depicted below.
  \begin{center}
    \begin{tikzpicture}[baseline=(a1.center)]
      \node at (-1, -0.5) {$\Imc$};
      \node[label=left:\phantom{$A$}] (a1) at
      (0, 0) {$a_1$};
      \node[below = of a1, label=left:\phantom{$A$}] (a2)
      {$a_2$};
      \draw[thick,-latex] (a1) to node[right, pos=0.45] {$r$} (a2);
    \end{tikzpicture} \qquad
    \begin{tikzpicture}[baseline=0pt]
      \node at (-1, -0.5) {$\Jmc$};
      \node[label=right:$A$] (a1) at (0, -0.5) {$b_1$};
    \end{tikzpicture}\qquad
    \begin{tikzpicture}[baseline=(a1.center)]
      \node at (-1, -0.5) {$\Kmc$};
      \node[] (a1) at (0, 0) {$c_1$};
      \node[below = of a1, label=right:$A$] (a2) {$c_2$};
      \draw[thick,-latex]
      (a1) to node[right, pos=0.45] {$r$} (a2);
    \end{tikzpicture}
  \end{center}

  Then $(P,N)$ with $P = \{(\Imc,a_1)\}$, $N = \{(\Jmc,b_1), (\Kmc,c_1)\}$ is a
  finite characterization of $A \equiv \exists r.A$. In fact, $(P,N)$ is
  obtained from the construction used in the proof of
  Theorem~\ref{thm: pointed chara of equivalences}, with redundant examples
  omitted. Now consider the collection of non-pointed examples
  $(P', N') = (\{\Imc\}, \{\Jmc,\Kmc\})$. While $A \equiv \exists r.A$ fits
  $(P', N')$, the concept equivalence $A \equiv \exists r. \exists r. \top$ also
  does. This is not accidental.
  Proposition~\ref{prop: eli concept inclusion non-pointed counter-example}
  below shows that $A \equiv \exists r.A$ does not admit a finite
  characterization by non-pointed examples.
\end{example}

\paragraph{Canonical Models and Frontiers.}
For an $\ELI$ concept~$C$, let $(\Imc_C, a_C)$ denote the \emph{canonical
pointed tree model} of $C$, that is, the finite pointed tree interpretation that
can be constructed in a straightforward recursive way from the structure of $C$
and is rooted at~$a_C$~\cite{aaai/JungLW20}.

Intimately linked to finite characterizations of concepts is the notion of
frontier, which, intuitively, captures all possible ways to weaken a concept.
\begin{definition}[Frontier]\label{def:frontier}
  Let $\Lmc\in\{\EL, \ELI\}$. An $\Lmc$ \emph{frontier} of an $\Lmc$ concept $C$
  is a set of $\Lmc$ concepts $\Fmc$ s.t.\
  \begin{enumerate}
    \item $\models C \sqsubseteq F$ and $\not\models F \sqsubseteq C$ for all
          $F \in \Fmc$,
    \item for all $\Lmc$ concepts $D$, if $\models C \sqsubseteq D$ and
          $\not\models D \sqsubseteq C$, then there is some $F\in \Fmc$ with
          $\models F \sqsubseteq D$.
  \end{enumerate}
\end{definition}

\begin{lemma}[\citet{cla/Kriegel18, tods/CateD22}]\label{lem:frontierpolytime}
  Let $\Lmc \in \{\EL, \ELI\}$. For all $\Lmc$ concepts $C$, an $\Lmc$ frontier
  of $C$ can be computed in polynomial time. %
\end{lemma}
For every \Lmc concept $C$, we use $\frontier{\Lmc}{C}$ to denote a fixed
frontier of $C$, as per Lemma~\ref{lem:frontierpolytime}.

\section{Concept Inclusions and Equivalences}
\label{sec: concept inclusions}

We investigate finite characterizations of concept inclusions and equivalences.
We first show that, provided the signature contains at least one role name,
tautological concept inclusions and equivalences are not finitely
characterizable, even using pointed examples. We next turn to the more relevant
non-tautological case, proving that then every \ELI concept inclusion and
equivalence is finitely characterizable by pointed examples. For $\EL$ concept
inclusions, finite characterizability is even possible by non-pointed examples.
By contrast, this is the case neither for $\EL$ concept equivalences nor for
$\ELI$ concept inclusions. We also show that semantically acyclic $\EL$ concept
equivalences admit finite characterizations in the non-pointed setting.

\begin{restatable}{proposition}{nochartautologies}
  \label{prop:tautologies}
  Let $\Lmc\in\{\EL, \ELI\}$. No tautological $\Lmc$ concept inclusion,
  equivalence, or ontology that contains at least one role name is finitely
  characterizable, %
  either by pointed or by non-pointed examples.
\end{restatable}
This is the case for concept inclusions because any finite characterization
$(P, N)$ of a tautological concept inclusion must satisfy $N = \emptyset$, and
then also admits the fitting non-tautological inclusion
$\exists r^n.\top \sqsubseteq \exists r^{n + 1}.\top$ where
$n=\max \{ |\Delta^\Imc| \mid \Imc \text{ occurs in } P \}$. By
Remark~\ref{rem:CIsvsCEs}, a similar argument applies to concept equivalences
and ontologies.

\medskip
The main result of this section is that when pointed examples are used, finite
characterizations of non-tautological $\ELI$ concept inclusions and equivalences
always exist, and thus the same is true for \EL.

\begin{restatable}{theorem}{equivalencespointedsimple}
  \label{thm: pointed chara of equivalences}
  Let $\Lmc\in\{\EL, \ELI\}$. Every non-tautological $\Lmc$ concept inclusion
  and equivalence is finitely characterizable by pointed tree examples.
  Moreover, such a characterization can be computed in polynomial time.
\end{restatable}
\begin{proof}[Proof sketch]
  By Remark~\ref{rem:CIsvsCEs}, it suffices to consider concept equivalences.
  Thus, let $C \equiv D$ be a non-tautological \Lmc concept equivalence. Let
  $X = \{C,D\} \cup \frontier{\Lmc}{C} \cup \frontier{\Lmc}{D}$. Then set
  \begin{align*}
    P &= \{(\Imc_E,a_E)\mid E\in X,\ (\Imc_E,a_E)\models^p C\equiv D\},\\
    N &= \{(\Imc_E,a_E)\mid E\in X,\ (\Imc_E,a_E)\not\models^p C\equiv D\}.
  \end{align*}
  Since every example in $(P,N)$ is the canonical pointed tree model of a
  concept, $(P,N)$ consists of tree examples and, by
  Lemma~\ref{lem:frontierpolytime}, it can be computed in polynomial time. We
  provide a proof sketch that $(P, N)$ is a finite characterization of
  $C \equiv D$.

  Directly by construction of $(P, N)$, $C \equiv D$ fits $(P, N)$. We argue
  that any $\Lmc$ concept equivalence $C' \equiv D'$ that fits $(P, N)$ is
  equivalent to $C \equiv D$. Intuitively, the examples $(\Imc_C, a_C)$ and
  $(\Imc_F, a_F)$ for $F \in \frontier{\Lmc}{C}$ ensure that one side of
  $C' \equiv D'$ must be equivalent to $C$, and likewise $(\Imc_D, a_D)$ and
  $(\Imc_F, a_F)$ for $F \in \frontier{\Lmc}{D}$ ensure that one side of
  $C' \equiv D'$ must be equivalent to $D$. These cannot be the same side, as we
  require that $C \equiv D$ is not tautological. Since we may freely swap $C'$
  and $D'$, we obtain that $\models C \equiv C'$ and $\models D \equiv D'$.
  Then, $C \equiv D$ and $C' \equiv D'$ must be equivalent. We remark that in
  contrast to the finite characterization of concepts we cannot assign the
  elements of $X$ to $P$ and $N$ in a predetermined way, as it may be the case
  that $\models C \sqsubseteq D$ or $\models D \sqsubseteq C$. \qedhere
\end{proof}

\begin{example}
  Let $\Lmc = \EL$ and consider the concept inclusion
  $A \sqsubseteq \exists r.A$, which is equivalent to the concept equivalence
  $A \equiv A \sqcap \exists r.A$. We have $\frontier{\EL}{A} = \{ \top \}$ and
  $\frontier{\EL}{A \sqcap \exists r.A} = \{ A \sqcap \exists r.\top, \exists
  r.A\}$, and thus the finite characterization is
  \begin{align*}
    P &= \{(\Imc_{A\sqcap \exists r. A}, a_{A \sqcap \exists r. A}), (\Imc_\top, a_\top), (\Imc_{\exists r.A}, a_{\exists r.A}) \},\\
    N &= \{(\Imc_{A}, a_{A}), (\Imc_{A \sqcap \exists r.\top}, a_{A \sqcap \exists r.\top})\}.
  \end{align*}

\end{example}
We next consider non-pointed examples, starting with a positive result.
\begin{restatable}{theorem}{elcisnonpointed}
  \label{thm: el cis non pointed}
  Every non-tautological $\EL$ concept inclusion is finitely characterizable by
  non-pointed examples. Moreover, a characterization can be computed in
  double-exponential time.
\end{restatable}
To prove Theorem~\ref{thm: el cis non pointed} for a concept inclusion
$C \sqsubseteq D$, we identify a set of positive examples and a single negative
example, computable in polynomial time and guaranteeing that
$\models C\equiv C'$ for every fitting $\EL$ concept inclusion
$C'\sqsubseteq D'$. An additional positive example then ensures
$C\sqsubseteq D\models C\sqsubseteq D'$, and thus
$C\sqsubseteq D\models C'\sqsubseteq D'$. To also achieve the converse
entailment, we show that if $C\sqsubseteq D'\not\models C\sqsubseteq D$, then
there is a countermodel of size at most single exponential in the size of
$C\sqsubseteq D$ and include all such bounded countermodels as negative
examples. We leave open whether the double-exponential bound is tight.

We next show that Theorem~\ref{thm: el cis non pointed} extends neither to $\EL$
concept equivalences nor to $\ELI$ concept inclusions.
\begin{restatable}{proposition}{elicinonpointed}
  \label{prop: eli concept inclusion non-pointed counter-example}
  The following are not finitely characterizable by non-pointed examples:
  \begin{enumerate}

    \item the $\EL$ concept equivalence $A \equiv \exists r.A$ w.r.t.\ $\EL$
          concept equivalences;

    \item the $\EL$ concept inclusion $\top \sqsubseteq \exists r.\top$
          w.r.t.\ $\ELI$ concept inclusions.

  \end{enumerate}

\end{restatable}

For Point~1, we prove that no finite set of non-pointed examples can distinguish
$A \equiv \exists r.A$ from all $A \equiv \exists r^p.A$ with $p$ prime. More
precisely, using Frobenius numbers we argue that every negative example for
$A \equiv \exists r.A$ can only exclude $A \equiv \exists r^p.A$ for a finite
number of primes $p$. For Point~2, we show that any finite set of non-pointed
examples for which $\top \sqsubseteq \exists r.\top$ is a fitting also admits
the concept inclusion
$\top \sqsubseteq \exists r^k.\exists {(r^-)}^{k + 1}. \top$ as a fitting, for
all $k \geq 1$.

\smallskip

We next consider a general class of acyclic concept inclusions and equivalences
and show that these admit finite characterizations in terms of non-pointed
examples. An $\EL$ concept inclusion $C \sqsubseteq D$ is \emph{semantically
acyclic} if there is no $\exists r. D' \in \subconcepts{D}$ with
$\models D' \sqsubseteq C$. Informally, this is equivalent to demanding that the
well-known restricted chase procedure from e.g.\ \cite{tcs/FaginKMP05}
terminates when applied to $\Imc_C$ under $C \sqsubseteq D$. An $\EL$ concept
equivalence $C \equiv D$ is \emph{semantically acyclic} if the concept
inclusions $C\sqsubseteq D$ and $D \sqsubseteq C$ are. It is not hard to see
that if $C \sqsubseteq D$ is semantically acyclic, then the equivalent concept
equivalence $C \equiv C \sqcap D$ is also semantically acyclic.
\begin{restatable}{theorem}{acyclicequivalences}
  \label{thm: nonpointed chara of acyclic equivalences}
  Every non-tautological semantically acyclic $\EL$ concept inclusion and
  equivalence is finitely characterizable by non-pointed tree examples
  w.r.t.\ all $\EL$ concept equivalences. Moreover, such a characterization can
  be computed in polynomial time.
\end{restatable}
\begin{proof}[Proof sketch]
  Let $C \equiv D$ be a non-tautological concept equivalence that is
  semantically acyclic and let $(P,N)$ be the finite collection of pointed
  examples that characterizes $C \equiv D$, obtained from the construction in
  the proof of Theorem~\ref{thm: pointed chara of equivalences}. Consider the
  collection of non-pointed examples $(P',N')$ with
  \begin{align*}
    P' &= \{\Imc \mid (\Imc,a)\in P\} \cup \{\Imc_{C\sqcap D}\} \text{ and}\\
    N' &= \{\Jmc \mid (\Jmc,b)\in N\}.
  \end{align*}
  It is clear that $C \equiv D$ fits $N'$. Without semantic acyclicity, there is
  clearly no guarantee that $C \equiv D$ fits $P'$ because all examples in $P'$
  are finite trees. It turns out, however, that $C \equiv D$ fits $P'$ since it
  is semantically acyclic. Moreover, every concept equivalence that fits
  $(P',N')$ also fits $(P,N)$. The additional positive example
  $\Imc_{C\sqcap D}$ forces any violation in the negative examples to occur at
  their distinguished points. Hence, by
  Theorem~\ref{thm: pointed chara of equivalences}, $(P',N')$ characterizes
  $C \equiv D$.
\end{proof}

We remark that for semantically acyclic concept inclusions,
Theorem~\ref{thm: nonpointed chara of acyclic equivalences} improves upon
Theorem~\ref{thm: el cis non pointed} because it guarantees tree examples that
can be computed in polynomial time, and the characterization is w.r.t.\ \EL
concept equivalences, rather than only inclusions. We leave open whether
Theorem~\ref{thm: nonpointed chara of acyclic equivalences} extends from \EL
to~\ELI.

\section{Ontologies}
\label{sec: ontologies}

We move on to investigate the finite characterizability of ontologies, which by
Remark~\ref{rem:CIsvsCEs} generalizes the case of concept inclusions and
equivalences. The negative results of
Proposition~\ref{prop: eli concept inclusion non-pointed counter-example} apply
also here: \EL and \ELI ontologies cannot be finitely characterized by
non-pointed examples. In contrast to concept equivalences, however, they also
cannot be characterized by pointed examples. Even worse, not even acyclic \EL
concept inclusions can be characterized w.r.t.\ \EL ontologies, as made precise
by the following proposition.

\begin{restatable}{proposition}{unrestrictedontologiespointed}
  \label{prop: unrestricted ontologies pointed counterexample}
  The $\EL$ ontology $\{A \sqsubseteq \exists r. \top\}$ is not finitely
  characterizable, either by pointed or by non-pointed examples.
\end{restatable}
This is because if $\Omc = \{A \sqsubseteq \exists r.\top\}$ fits a collection
of examples $(P, N)$, then
$\Omc \cup \{ \exists r^n.\top \sqsubseteq \exists r^{n + 1}.\top\}$ also fits
$(P,N)$ whenever every interpretation occurring in \(P\) has at most \(n\)
elements. The exact argument is similar to the one used in the proof of
Proposition~\ref{prop:tautologies}.

We now identify classes of \EL and \ELI ontologies that permit finite
characterizations, starting with left-atomic ontologies.
Proposition~\ref{prop: unrestricted ontologies pointed counterexample} shows
that left-atomic \EL ontologies are not finitely characterizable w.r.t.\ \EL
ontologies. %
In the non-pointed case, this can be strengthened to be w.r.t.\ left-atomic \EL
ontologies. In fact, this follows from the proof of
Proposition~\ref{prop: eli concept inclusion non-pointed counter-example} which
establishes non-characterizability of the concept equivalence
$A \equiv \exists r.A$ even w.r.t.\ left-atomic \EL concept equivalences.
\begin{restatable}{proposition}{leftatomicnonpointed}
  \label{prop: left-atomic non-pointed}
  The left-atomic \EL ontology $\{ A \equiv \exists r.A\}$ is not finitely
  characterizable by non-pointed examples.
\end{restatable}

Using pointed examples improves the situation. In the following, we consider the
finite characterizability of left-atomic \EL ontologies w.r.t.\ left-atomic \EL
ontologies and show the following main result.
\begin{restatable}{theorem}{laop}
  \label{thm: left-atomic ontologies pointed}
  Every left-atomic $\EL$ ontology is finitely characterizable by pointed tree
  examples.
\end{restatable}

To prepare for the proof of Theorem~\ref{thm: left-atomic ontologies pointed},
we extend the notion of role depth to concept inclusions, concept equivalences
and non-empty ontologies in the natural way:
$\rd{C \sqsubseteq D} = \rd{C \equiv D} $ $= \max\{\rd{C}, \rd{D}\}$ and
$\rd{\Omc} = \max\{\rd{\alpha} \mid \alpha \in \Omc\}$. Additionally, set
$\rd{\emptyset} = 0$. We assume without loss of generality that left-atomic
ontologies $\Omc$ contain only concept equivalences and that for every concept
name $A \in \sig{\Omc}$, there is at least one concept equivalence
$A \equiv C \in \Omc$. This is possible by Remark~\ref{rem:CIsvsCEs} and since
the concept equivalence $A \equiv A$ is a tautology.

The central property of left-atomic ontologies that we use to obtain a finite
characterization by pointed examples is the following.
\begin{restatable}{lemma}{lemsaturationproperties}
  \label{lem:saturation-properties}
  For all left-atomic $\EL$ ontologies $\Omc, \Omc'$ such that
  $\sig{\Omc'}\cap\NC \subseteq \sig{\Omc}$ and $\Omc \not \models \Omc'$, there
  exists an \EL concept $C$ such that $\sig{C} \subseteq \sig{\Omc}$,
  $\rd{C} \leq \rd{\Omc}$, $(\Imc_C, a_C) \models^p \Omc$, and
  $(\Imc_C, a_C) \not \models^p \Omc'$.
\end{restatable}
To prove Lemma~\ref{lem:saturation-properties}, we choose a concept equivalence
$A \equiv D \in \Omc'$ with $\Omc \not\models A \equiv D$. First assume
$\rd{D}\leq\rd{\Omc}$. We choose $E=A$ if $\Omc \not\models A \sqsubseteq D$ and
$E=D$ otherwise. The desired concept $C$ is then obtained by taking, up to
equivalence, the conjunction of all \EL concepts $F$ such that
$\Omc \models E \sqsubseteq F$, $\mn{sig}(F) \subseteq \mn{sig}(\Omc)$, and
$\mn{rd}(F) \leq \rd{\Omc}$. Using left-atomicity of $\Omc$ it is easy to show
that $(\Imc_C,a_C) \models^p \Omc$, while the choice of $E$ ensures that
$(\Imc_C,a_C) \not\models^p \Omc'$. If $\rd{D}>\rd{\Omc}$, then we choose $E=A$,
construct $C$ in the same way, and apply an argument based on role depth.

\smallskip

The main virtue of Lemma~\ref{lem:saturation-properties} is that the role depth
of $C$ is bounded by that of $\Omc$, not of $\Omc'$. To see that this is helpful
for a finite characterization, think of \Omc as the ontology that we want to
characterize and of $\Omc'$ as ranging over infinitely many non-equivalent
ontologies that we want to exclude. Since, up to equivalence, there are only
finitely many \EL concepts of any fixed maximum role depth and in a fixed
signature, Lemma~\ref{lem:saturation-properties} enables us to exclude all these
$\Omc'$ using only finitely many examples. Lemma~\ref{lem:saturation-properties}
is specific to left-atomic ontologies. If $\Omc'$ with
$\sig{\Omc'} \subseteq \sig{\Omc}$ is not left-atomic, we still find a concept
$C$ as in the lemma, but its role depth depends on that of $\Omc'$. This is
because we want to falsify $\Omc'$ and thus need to make the left-hand side of
some concept inclusion or equivalence in $\Omc'$ true. We now prove
Theorem~\ref{thm: left-atomic ontologies pointed}.
\begin{proof}[Proof sketch]
  Let $\Omc$ be a left-atomic \EL ontology. Choose a set $\Gamma$ of \EL
  concepts $C$ with $\mn{sig}(C) \subseteq \mn{sig}(\Omc)$ and
  $\mn{rd}(C) \leq \mn{rd}(\Omc)$ that satisfies:
  \begin{enumerate}
    \item if $C_1,C_2 \in \Gamma$ are distinct, then
          $\not\models C_1 \equiv C_2$;
    \item for every \EL concept $C$ with $\mn{sig}(C) \subseteq \mn{sig}(\Omc)$
          and $\mn{rd}(C) \leq \mn{rd}(\Omc)$, there is a $C' \in \Gamma$ with
          $\models C \equiv C'$.
  \end{enumerate}
  Then $\Gamma$ is finite because there are only finitely many pairwise
  non-equivalent \EL concepts of bounded role depth and fixed signature. We may
  thus set
  \begin{align*}
    P &= \{(\Imc_C, a_{C}) \mid C \in \Gamma \text{ and } (\Imc_C, a_{C}) \models^p \Omc\}\ \text{and}\\
    N &= \{(\Imc_{C}, a_{C}) \mid C \in \Gamma \text{ and } (\Imc_C, a_{C}) \not \models^p \Omc\}.
  \end{align*}

  We show that $(P,N)$ is a finite characterization of $\Omc$. By
  Lemma~\ref{lem:saturation-properties}, any left-atomic $\EL$ ontology $\Omc'$
  that fits $P$ satisfies $\Omc \models \Omc'$.

  If $\Omc'$ also fits $N$, then consider the ontology $\Omc''$ that consists of
  all concept equivalences $A\equiv C$ entailed by $\Omc'$ with $C\in\Gamma$.
  Then $\Omc'\models\Omc''$, $\rd{\Omc''}\leq\rd{\Omc}$, and $\Omc''$ fits $N$.
  Lemma~\ref{lem:saturation-properties}, applied with $\Omc''$ as \Omc and \Omc
  as $\Omc'$, then yields $\Omc''\models\Omc$. Consequently, $\Omc'\models\Omc$.
\end{proof}

It is well-known that the number of non-equivalent $\EL$ concepts grows
non-elementarily with the role depth. Thus, the finite characterization
constructed in the proof of Theorem~\ref{thm: left-atomic ontologies pointed}
contains non-elementarily many examples. We show that this cannot be
significantly improved, even if we consider only ontologies that are
(syntactically) acyclic. A left-atomic \ELI ontology $\Omc$ is \emph{acyclic} if
there are no $k \geq 1$ and $A_1\circ_1 C_1,\ldots,A_k\circ_k C_k\in\Omc$, with
$\circ_i\in\{\sqsubseteq,\equiv\}$, such that $A_{i+1}\in\subconcepts{C_i}$ for
$1 \leq i \leq k$ where $A_{k+1} := A_1$. For $m,k\geq 1$, define
$m \mathrel{\uparrow\uparrow} 0 = 1$ and
$m \mathrel{\uparrow\uparrow} k = m^{m \mathrel{\uparrow\uparrow} (k - 1)}$.

\begin{restatable}{theorem}{theoremleftatomiclowerbound}
  \label{thm:left-atomic-lower-bound}
  For all $n\geq 1$, there is an acyclic left-atomic $\EL$ ontology $\Omc_n$ of
  role depth $n$ and size $O(n)$ over a fixed signature, such that for every
  finite characterization $(P,N)$ of $\Omc_n$ by pointed examples,
  $ |N| \geq 2\mathrel{\uparrow\uparrow} (n+1) $.
\end{restatable}
The proof of Theorem~\ref{thm:left-atomic-lower-bound} uses, for $n \geq 1$, the
ontology
\[
  \Omc_n = \{ B_1\equiv \exists r.\top,\quad B_2\equiv \exists r.C_n ,\quad
  B_1\sqsubseteq B_2 \}
\]
where $C_n = \exists s^{n-1} . (A_1 \sqcap \cdots \sqcap A_4)$. Clearly
$\Omc_n \models B_1 \equiv B_2$. We show that there is a set of at least
$2\uparrow\uparrow (n+1)$ concepts $X_n$ such that for all distinct
$E,F \in X_n$, we have $\models C_n \sqsubseteq E$ and
$\not\models E \sqsubseteq F$. Every $E \in X_n$ gives rise to an ontology
\begin{align*}
  \Omc_E &\coloneq \{ B_1\equiv \exists r.\top,\ \ B_2\equiv \exists r. E,\ \
           B_2\sqsubseteq \exists r.C_n \}\cup {}\\
         &\phantom{{}\coloneq{}}
           \{B_1\sqsubseteq \exists r. F \mid F\in X_n,\ F\neq E\}.
\end{align*}
One can show that $(\Imc,a) \models^p \Omc_n$ implies
$(\Imc,a) \models^p \Omc_E$ and thus the negative examples of any finite
characterization of $\Omc_n$ must exclude all these ontologies $\Omc_E$.
However, any negative example can exclude at most a single ontology~$\Omc_E$.

\smallskip

Returning to Theorem~\ref{thm: left-atomic ontologies pointed}, we observe that
the result cannot be generalized from \EL to \ELI, even for acyclic ontologies.
\begin{restatable}{proposition}{propositionELIleftatomicfails}
  \label{prop: left-atomic ELI ontologies counterexample}
  The acyclic left-atomic \EL ontology
  \begin{align*}
    \Omc = \{{} & B_1 \sqsubseteq \exists s. \exists r.A, \quad B_1 \equiv \exists s .\exists r. \top, \quad \\
                & B_2 \sqsubseteq \exists s. \exists r.A, \quad B_2 \equiv \exists s. \exists r.\top\}
  \end{align*}
  is not finitely characterizable w.r.t.\ acyclic left-atomic $\ELI$ ontologies
  by pointed examples.
\end{restatable}

Similarly to the proof of Theorem~\ref{thm:left-atomic-lower-bound},
$\Omc \models B_1 \equiv B_2$ and the negative examples in a finite
characterization of $\Omc$ must exclude all ontologies $\Omc'$ such that
$(\Imc,a) \models^p \Omc$ implies $(\Imc,a) \models^p \Omc'$ and
$\Omc' \not \models B_1 \equiv B_2$. Each negative example can, however, exclude
only finitely many ontologies $\Omc'$ from a suitable family with
$\Omc' \models B_1 \equiv \exists s.(\exists r.\exists r^-)^n.\exists r.A$ for
$n \geq 1$, implying that no finite characterization exists.

\smallskip

The proofs of Theorem~\ref{thm:left-atomic-lower-bound} and
Proposition~\ref{prop: left-atomic ELI ontologies counterexample} crucially use
concept equivalences. We now restrict our attention to ontologies without
concept equivalences. We call an $\ELI$ ontology \Omc \emph{primitive} if it is
left-atomic and contains only concept inclusions. In the absence of concept
equivalences, finite characterizability is regained for $\ELI$, and the
characterizations need only be of single-exponential size.

\begin{restatable}{theorem}{theoremELIleftatomiconlyinclusions}
  \label{thm: eli left-atomic only inclusions}
  Let $\Lmc \in \{\EL,\ELI\}$. Every primitive \Lmc ontology is finitely
  characterizable by pointed examples. Moreover, a characterization can be
  computed in single-exponential time.
\end{restatable}
The restriction to concept inclusions allows us to construct the examples in the
finite characterization in a more goal-directed way. For an ontology $\Omc$ to
be characterized, we only need one positive example for each concept name $A$ in
$\sig{\Omc}$. All that we want from that example is that it satisfies every
right-hand side $C$ of an inclusion in $\Omc$ for which
$\Omc\models^p A\sqsubseteq C$. This only requires a linear number of examples,
each of linear size.
Proposition~\ref{prop: left-atomic ELI ontologies counterexample} shows that we
would need an infinite number of negative examples to characterize left-atomic
\ELI ontologies that include concept equivalences. Without concept equivalences,
however, an exponential number of negative examples suffices: one for each type,
defined over the subconcepts of $\Omc$, that violates a concept inclusion in
$\Omc$. These examples can be obtained by adapting the construction of
\emph{\ELI split partners} from~\citet{kr/FortinKRSWZ22}. We obtain at most
exponentially many examples, each of at most single-exponential size.

We next observe that the number of examples cannot be significantly reduced,
even if we only consider \EL.
\begin{restatable}{theorem}{theoremLAinclusiononlylowerbound}
  \label{thm:inclusion-only-lower-bound}
  For all $n\geq 1$, there is a primitive $\EL$ ontology $\Omc_n$ of size $O(n)$
  that uses $n+1$ concept names and no role names, such that $|N|\geq 2^n-1$ for
  every finite characterization $(P,N)$ of~$\Omc_n$ by pointed examples.
\end{restatable}
To prove Theorem~\ref{thm:inclusion-only-lower-bound}, we use the ontologies
$\Omc_n = \{ A_0 \sqsubseteq A_i, A_i \sqsubseteq A_0 \mid 1 \leq i \leq n\}$
which compactly represents that the concept names $A_0, \ldots, A_n$ are
equivalent. There is an exponential number of ontologies $\Omc'$ with
$\Omc_n \models \Omc'$ that partition $A_0, \ldots, A_n$ into two sets of
concept names and only imply equivalence within each of the sets, but not across
them. It can be shown, however, that each negative example can only exclude a
single such ontology $\Omc'$.

The proof of Theorem~\ref{thm:inclusion-only-lower-bound} relies on %
cyclic ontologies. It thus makes sense to consider acyclic primitive \EL
ontologies. It turns out that for these, finite characterizations of polynomial
size are possible, even w.r.t.\ primitive \EL ontologies.
\begin{restatable}{theorem}{theoremELacyclicleftatomiconlyinclusions}
  \label{thm:EL-acyclic-left-atomic-only-CIs}
  Every acyclic primitive $\EL$ ontology is finitely characterizable by pointed
  examples w.r.t.\ primitive \EL ontologies. Moreover, a characterization can be
  computed in polynomial time.
\end{restatable}
To show this, we use the same (polynomially many) positive examples as in the
proof of Theorem~\ref{thm: eli left-atomic only inclusions}. In contrast to
Theorem~\ref{thm: eli left-atomic only inclusions}, however, we do not require
an exponential number of negative examples due to the acyclicity. Moreover, we
no longer need negative examples of exponential size as we can now construct
them from \EL simulation duals, which may be viewed as split partners for \EL,
but are much simpler than $\ELI$ split partners. In particular, $\EL$ simulation
duals can be constructed in polynomial time~\cite{ijcai/CateFJL23}.

\medskip

We leave open whether acyclic primitive \ELI ontologies also admit finite
characterizations that can be computed in polynomial time.

\section{Conclusion}

We have studied the finite characterizability of concept inclusions, concept
equivalences, and ontologies formulated in the description logics $\EL$ and
$\ELI$, considering both pointed and non-pointed examples. Our results reveal
that pointed examples are strictly more expressive than non-pointed examples,
yielding finite characterizations in several cases where non-pointed examples do
not. They can also enable smaller characterizations of simpler shape. In
particular, this is the case for $\EL$ concept inclusions, where pointed
examples enable characterizations that can be computed in polynomial time and
take the shape of trees, while our construction for non-pointed examples
requires double-exponential time and does not yield trees.

An interesting direction for future work is classes of existential rules that
generalize \EL and \ELI, such as frontier-guarded rules, and the question of
finite characterizability of both individual rules and ontologies consisting of
such rules. We would also like to study the complexity of deciding whether a
given collection of pointed examples admits a fitting existential rule ontology.
The corresponding problem for non-pointed examples was studied
in~\cite{kr/HosemannJLR25}. Another direction is to further explore the
connection with exact learning. The negative results in this paper imply that,
in their respective settings, exact learning using membership queries alone is
impossible. For the positive cases with characterizations of polynomial size, an
open question is whether exact learning is possible with only polynomially many
membership queries.

\newpage

\section*{Acknowledgements}
This work is partly supported by BMFTR (Federal Ministry of Research, Technology
and Space) in DAAD project 57616814 (SECAI, School of Embedded Composite AI) as
part of the program Konrad Zuse Schools of Excellence in Artificial
Intelligence.

The research reported in this paper has been supported by the German Research
Foundation DFG, as part of Collaborative Research Center
(Sonderforschungsbereich) 1320 Project-ID 329551904 “EASE~- Everyday Activity
Science and Engineering”, University of Bremen (http://www.easecrc.org/).

Carsten Lutz was supported by DFG project LU 1417/4-1.

\bibliography{bib}

\newpage

\appendix

\begin{center}
  {\LARGE\bfseries Appendix}
\end{center}

\section*{Additional Preliminaries}

For $\Lmc\in\{\EL,\ELI\}$ and a finite set of \Lmc concepts
$S = \{C_1,\ldots, C_n\}$, we write $\bigsqcap S$ for
$C_1 \sqcap \cdots \sqcap C_n$, and define $\bigsqcap \emptyset \coloneq \top$.
For \Lmc concept inclusions and equivalences, we define $\subconcepts{C
\sqsubseteq D} = \subconcepts{C \equiv D} = \subconcepts{C} \cup
\subconcepts{D}$. For an $\Lmc$ ontology $\Omc$, we define $\subconcepts{\Omc} =
\bigcup\{\subconcepts{C}\cup\subconcepts{D}\mid C\circ D\in\Omc,\
\circ\in\{\sqsubseteq,\equiv\}\}$.

The expressive power of \EL and \ELI is closely linked to simulations. With an
\emph{\EL role}, we mean a role name. An \emph{\ELI role} is a role name or an
\emph{inverse role} $r^-$, with $r$ a role name. For interpretations $\Imc$,
$\Jmc$ and $\Lmc \in \{ \EL,\ELI\}$, we call a relation
$Z\subseteq \Delta^\Imc \times \Delta^\Jmc$ an \Lmc \emph{simulation} from
$\Imc$ to $\Jmc$ if it satisfies the following conditions for all
$(a, a') \in Z$:
\begin{enumerate}
  \item $a\in A^\Imc$ implies $a'\in A^\Jmc$ for all $A\in\NC$.
  \item For all $\Lmc$ roles $r$ and $(a,b)\in r^\Imc$, there exists some
        $(a',b')\in r^\Jmc$ with $(b,b') \in Z$.
\end{enumerate}
For pointed interpretations $(\Imc,a)$, $(\Jmc,b)$ we write
$(\Imc,a) \preceq_\Lmc (\Jmc,b)$ to denote the existence of an \Lmc simulation
$Z$ from $\Imc$ to $\Jmc$ with $(a,b)\in Z$.

\begin{lemma}\label{lem: simulation and concept}
  Let $\Lmc \in \{\EL, \ELI\}$. For all pointed interpretations $(\Imc, a)$ and
  $(\Jmc, b)$ with $(\Imc, a) \preceq_\Lmc (\Jmc, b)$, and for all $\Lmc$
  concepts $C$, it holds that $a \in C^\Imc$ implies $b \in C^\Jmc$.
\end{lemma}

\begin{lemma}\label{lem: simulation and canonical model}
  Let $\Lmc\in\{\EL, \ELI\}$. For all $\Lmc$ concepts $C$ and pointed
  interpretations $(\Imc,a)$, it holds that $a \in C^{\Imc}$ if and only if
  $(\Imc_C,a_C) \preceq_\Lmc (\Imc,a)$.
\end{lemma}

The \emph{compact canonical model} of an $\EL$ concept $C$ and an $\EL$ ontology
$\Omc$ is the interpretation $\Imc_{C, \Omc}$ where
\begin{align*}
  \Delta^{\Imc_{C, \Omc}} & = \{a_C\} \cup \{a_{D} \mid \exists r. D \in \subconcepts{C} \cup \subconcepts{\Omc} \} \\
  A^{\Imc_{C, \Omc}}      & = \{ a_D \in \Delta^{\Imc_{C, \Omc}} \mid \Omc \models D \sqsubseteq A \} \\
  r^{\Imc_{C, \Omc}}      & = \{ (a_D, a_E) \in \Delta^{\Imc_{C, \Omc}} \!\times\! \Delta^{\Imc_{C, \Omc}} \mid \Omc \models D \sqsubseteq \exists r.E \},
\end{align*}
for all $A \in \NC$ and $r \in \NR$. It is well known that
$\Imc_{C, \Omc} \models \Omc$.

\begin{lemma}[\citet{cade/LutzW07}]\label{lem: tbox model entailment}
  For all $\EL$ concept inclusions $C\sqsubseteq D$ and $\EL$ ontologies $\Omc$,
  the following are equivalent:
  \begin{enumerate}
    \item $\Omc \models C\sqsubseteq D$,
    \item $a_C\in D^{\Imc_{C, \Omc}}$.
  \end{enumerate}
\end{lemma}

Let $\Lmc\in\{\EL,\ELI\}$. The \emph{point-universal model} of an \Lmc concept
$C$ and a primitive \Lmc ontology
$\Omc=\{A_1\sqsubseteq D_1,\ldots,A_n\sqsubseteq D_n\}$ is the pointed
interpretation $(\Imc^p_{C,\Omc},a_{C,\Omc})=(\Imc_E,a_E)$, where
\[
  E=C\sqcap \bigsqcap_{\substack{1\leq i\leq n\\
  \Omc\models^p C\sqsubseteq D_i}}D_i.
\]

\begin{lemma}
  \label{lem: point-universal models}
  Let $\Lmc\in\{\EL,\ELI\}$. For all \Lmc concept inclusions $C \sqsubseteq D$
  and primitive \Lmc ontologies $\Omc$, the following are equivalent:
  \begin{enumerate}
    \item $\Omc\models^p C\sqsubseteq D$,
    \item $a_{C,\Omc}\in D^{\Imc^p_{C,\Omc}}$.
  \end{enumerate}
\end{lemma}
\begin{proof}
  Let $(\Imc^p_{C,\Omc},a_{C,\Omc})=(\Imc_E,a_E)$. We first show that
  $(\Imc_E,a_E)\models^p\Omc$. Let $A\sqsubseteq D\in\Omc$ and assume
  $a_E\in A^{\Imc_E}$. Then $\models E\sqsubseteq A$. Every pointed model of
  $\Omc$ that satisfies $C$ satisfies all conjuncts of $E$, hence also $A$ and
  therefore $D$. Thus $\Omc\models^p C\sqsubseteq D$, so $D$ is a conjunct of
  $E$ and $a_E\in D^{\Imc_E}$.

  If $\Omc\models^p C\sqsubseteq D$, then $a_E\in C^{\Imc_E}$ and
  $(\Imc_E,a_E)\models^p\Omc$ imply $a_E\in D^{\Imc_E}$. Conversely, if
  $a_E\in D^{\Imc_E}$, then $\models E\sqsubseteq D$. Every pointed model of
  $\Omc$ that satisfies $C$ satisfies all conjuncts of $E$, and therefore $D$.
  Hence $\Omc\models^p C\sqsubseteq D$.
\end{proof}

\subsection{Frontiers of $\EL$ and $\ELI$ Concepts}

For completeness, we give the polynomial-time construction of
$\frontier{\ELI}{C}$ from~\cite{tods/CateD22, funkFrontiersExactLearning2022}.
This construction also allows us to construct $\frontier{\EL}{C}$ in polynomial
time. For notational convenience, we carry out the construction using pointed
tree interpretations rather than concepts. The corresponding frontiers of $\Lmc$
concepts according to Definition~\ref{def:frontier} are obtained by viewing
these pointed tree interpretations as concepts in the respective language.

An $\ELI$ concept $C$ is minimal if there is no
$a \in \Delta^{\Imc_C} \setminus \{a_C\}$ such that
\[
  (\Imc_C, a_C) \preceq_\ELI (\Imc_C', a_C)
\]
where $\Imc_C'$ is the restriction of $\Imc_C$ to
$\Delta^{\Imc_C} \setminus \{a\}$. Every $\ELI$ concept is equivalent to a
minimal $\ELI$ concept that can be computed in polynomial
time~\cite{ijcai/FunkJL21}, and the same holds for $\EL$ concepts.

Let $\Lmc \in \{\EL, \ELI\}$ and $C$ be an $\Lmc$ concept. We assume without
loss of generality that $C$ is minimal and construct $\frontier{\Lmc}{C}$ as
follows.

The undirected graph underlying the canonical model $(\Imc_C, a_C)$ of $C$ is a
tree. Let $T_C$ denote the directed tree obtained from rooting this tree in
$a_C$. For every $a\in\Delta^{\Imc_C}\setminus\{a_C\}$, let $\mathsf{pred}(a)$
denote its unique predecessor in $T_C$. For every $a\in\Delta^{\Imc_C}$, let
$\mathsf{succ}(a)$ denote the (potentially empty) set of its successors in
$T_C$. Moreover, let $\Imc_C\vert_a$ be the subinterpretation of $\Imc_C$
induced by taking the subtree of $T_C$ at $a$.

The construction of $\frontier{\Lmc}{C}$ now proceeds in two steps. First, a set
of generalizations of $C$ is computed inductively. Then, copies of $C$ are
attached via inverse roles to ensure that the generalizations are a frontier.

Step 1: \textbf{Generalize.} For every $a\in \Delta^{\Imc_C}$, define the set
$\mathsf{Gen}(C,a)$ of pointed interpretations inductively on the tree structure
of $T_C$. Each element $(\Imc, a) \in \mathsf{Gen}(C,a)$ is obtained from the
pointed interpretation $(\Imc_C\vert_a, a)$ by doing exactly one of the
following:
\begin{enumerate}
  \item Choose a concept name $A$ with $a\in A^{\Imc_C\vert_a}$. Let $\Imc$ be
        identical to $\Imc_C\vert_a$ except for
        $A^\Imc = A^{\Imc_C\vert_a} \setminus\{a\}$.
  \item Choose some $b\in \mathsf{succ}(a)$. Let $\Imc$ be obtained from the
        subinterpretation of $\Imc_C\vert_a$ induced by
        $\Delta^{\Imc_C\vert_a}\setminus \Delta^{\Imc_C\vert_b}$, by adding for
        every $(\Jmc,b)\in \mathsf{Gen}(C, b)$, a fresh copy $(\Jmc',b')$ of
        $(\Jmc,b)$, and connecting $a$ to $b'$ by the same role name and in the
        same direction as the role between $a$ and $b$ in $\Imc_C\vert_a$.
\end{enumerate}

For frontiers of $\EL$ concepts this suffices and
$\frontier{\EL}{C} = \mathsf{Gen}(C, a_C)$. For $\ELI$ frontiers, we proceed
with the second step to obtain $\frontier{\ELI}{C}$.

For every $a\in \Delta^{\Imc_C}$, every $(\Imc,a)\in \mathsf{Gen}(C,a)$, and
every $b\in \Delta^\Imc$, we define the element
$b^\downarrow \in \Delta^{\Imc_C}$ recursively as follows. If
$b\in \Delta^{\Imc_C\vert_a}$, then $b^\downarrow \coloneq b$. Otherwise, $b$
belongs to the domain $\Delta^{\Jmc'}$ of a copy $(\Jmc',c')$ of some
$(\Jmc,c)\in \mathsf{Gen}(C,c)$, where $c\in\mathsf{succ}(a)$, that was added in
Step~1.2. So $b$ is the copy of some $d\in \Delta^\Jmc$, and we set
$b^\downarrow \coloneq d^\downarrow$.

Step 2: \textbf{Compensate.} We construct $\frontier{\ELI}{C}$ from
$\mathsf{Gen}(C,a_C)$ as follows. For every $(\Imc,a_C)\in \mathsf{Gen}(C,a_C)$
we obtain $(\Jmc, a_C)$ by starting with $(\Imc,a_C)$, and for every
$a\in \Delta^{\Imc} \setminus \{a_C\}$, we add a fresh copy $\Imc'_C$ of
$\Imc_C$ and connect the copy of the element $\mathsf{pred}(a^\downarrow)$ in
$\Delta^{\Imc'_C}$ to $a$ by the same role name and in the same direction as the
role between $\mathsf{pred}(a^\downarrow)$ and $a^\downarrow$ in $\Imc_C$. Then
$(\Jmc, a_C)\in \frontier{\ELI}{C}$.

\begin{proposition}[\citet{tods/CateD22, funkFrontiersExactLearning2022}]
  For $\Lmc\in\{\EL, \ELI\}$ and an \Lmc concept $C$, $\frontier{\Lmc}{C}$ is an
  \Lmc frontier of $C$.
\end{proposition}

\subsection{Simulation Duals of $\EL$ Concepts}

\begin{definition}[$\EL$ Simulation Dual]\label{def:simdual}
  Let $C$ be an \EL concept and $\Sigma$ a signature with
  $\sig{C} \subseteq \Sigma$. An \emph{$\EL$ simulation dual} of $C$ over
  $\Sigma$ is a set of pointed interpretations $\mathcal{D}$ such that for all
  pointed interpretations $(\Imc,a)$ that interpret only symbols from $\Sigma$
  as non-empty it holds that:
  \[
    (\Imc_C, a_C) \preceq_\EL (\Imc,a) \text{ iff } \forall
    (\Jmc,b)\in \mathcal{D}: (\Imc,a) \not\preceq_\EL (\Jmc,b).
  \]
\end{definition}

\begin{proposition}[\citet{ijcai/CateFJL23}]
  For every $\EL$ concept $C$ and finite signature $\Sigma$ with
  $\sig{C} \subseteq \Sigma$, an $\EL$ simulation dual of $C$ over $\Sigma$
  exists and can be computed in polynomial time. We denote this simulation dual
  by $\dual{\Sigma}{C}$.
\end{proposition}

For completeness, we show how an $\EL$ simulation dual of an $\EL$ concept $C$
can be constructed in polynomial time. Let $C$ be an \EL concept and let
$\Sigma$ be a finite signature with $\sig{C} \subseteq \Sigma$. We again assume
without loss of generality that $C$ is minimal. In the following construction,
all concept and role names outside $\Sigma$ are interpreted as empty.

We construct the set $\dual{\Sigma}{C}$ of pointed interpretations inductively
as follows.
\begin{itemize}
  \item[] $\dual{\Sigma}{\top} = \emptyset$.
  \item[] $\dual{\Sigma}{A} = \{ (\Jmc_A, a_A) \}$, where
    \begin{align*}
      \Delta^{\Jmc_A} &= \{a_A, a_\bot\},\\
      A^{\Jmc_A}      &= \{ a_\bot \},\\
      B^{\Jmc_A}      &= \{a_\bot, a_A\} \quad\text{for all }  B \in \NC \cap \Sigma \setminus \{A\},\\
      r^{\Jmc_A}      &= \{(a_A, a_\bot), (a_\bot, a_\bot)\} \quad\text{for all } r \in \NR \cap \Sigma.
    \end{align*}
  \item[] $\dual{\Sigma}{\exists r.D} = \{ (\Jmc_{\exists r.D}, a_{\exists r.D})
          \}$, where
    \allowdisplaybreaks
    \begin{align*}
      \Delta^{\Jmc_{\exists r.D}} &= \{ a_{\exists r.D}, a_\bot \} \cup \quad \bigcup_{\mathclap{(\Jmc_E, a_E) \in \dual{\Sigma}{D}}} \Delta^{\Jmc_E},\\
      A^{\Jmc_{\exists r.D}}      &= \{ a_{\exists r.D}, a_\bot \} \cup \\
                                  & \phantom{{}={}} \bigcup_{\mathclap{(\Jmc_E, a_E) \in \dual{\Sigma}{D}}} A^{\Jmc_E} \quad\text{for all } A \in \NC \cap \Sigma,\\
      r^{\Jmc_{\exists r.D}}      &= \{(a_\bot, a_\bot)\} \cup{}\\
                                  &\phantom{{}={}}\{ (a_{\exists r.D}, a_E) \mid (\Jmc_E, a_E) \in \dual{\Sigma}{D}\} \cup{}\\
                                  &\phantom{{}={}}\bigcup_{\mathclap{(\Jmc_E, a_E) \in \dual{\Sigma}{D}}} r^{\Jmc_E},\\
      s^{\Jmc_{\exists r.D}}      &= \{(a_{\exists r.D}, a_\bot), (a_\bot, a_\bot)\} \cup{}\\
                                  &\phantom{{}={}}\bigcup_{\mathclap{(\Jmc_E, a_E) \in \dual{\Sigma}{D}}} s^{\Jmc_E} \quad\text{for all } s \in \NR \cap \Sigma \setminus \{ r \}.
    \end{align*}
  \item[] $\dual{\Sigma}{D_1 \sqcap D_2} = \dual{\Sigma}{D_1} \cup
          \dual{\Sigma}{D_2}$.
\end{itemize}

\begin{proposition}[\citet{ijcai/CateFJL23}]
  $\dual{\Sigma}{C}$ is a simulation dual of $C$.
\end{proposition}

\section*{Proofs of Section~\ref{sec: prelims}}

\nonpointedtopointed*

\begin{proof}
  Let $(P, N)$ be a finite collection of non-pointed examples that characterizes
  $\Omc$ w.r.t.~\Csf. Set
  \begin{align*}
    P' = & \bigcup_{\Imc\in  P}\{(\Imc,a) \mid a\in\Delta^\Imc\} \text{ and}\\
    N' = & \bigcup_{\Jmc\in N} \{(\Jmc,b) \mid b\in \Delta^\Jmc,
           (\Jmc,b)\not\models^p \Omc \}.
  \end{align*}
  Clearly, $(P',N')$ can be constructed in polynomial time and is a collection
  of pointed examples. From the definition of $(P', N')$ it is straightforward
  to see that $\Omc$ fits $(P', N')$. To show that $(P', N')$ characterizes
  $\Omc$ w.r.t.~\Csf, we need to prove that any ontology from \Csf that fits
  $(P', N')$ is equivalent to~$\Omc$.

  Let $\Omc' \in \Csf$ be an ontology that fits $(P', N')$ with
  $\sig{\Omc'} \subseteq \sig{\Omc}$. We show that $\Omc'$ also fits $(P, N)$,
  which entails that $\Omc'$ is equivalent to $\Omc$ since $(P, N)$
  characterizes $\Omc$ w.r.t.~\Csf. Let $\Imc\in P$. As $\Omc'$ fits $P'$ and,
  for every $a \in \Delta^{\Imc}$, $(\Imc, a) \in P'$,
  $(\Imc, a) \models^p \Omc'$ and therefore $\Imc \models \Omc'$. Now let
  $\Jmc\in N$. Then there must be some $b\in\Delta^\Jmc$ with $(\Jmc,b)\in N'$.
  Since $\Omc'$ fits $N'$, we must have $(\Jmc,b)\not\models^p \Omc'$. This
  implies $\Jmc \not\models \Omc'$, as required.
\end{proof}

\section*{Proofs of Section~\ref{sec: concept inclusions}}

\nochartautologies*
\begin{proof}
  By Lemma~\ref{lem:nonpointed2pointed}, it suffices to consider pointed
  examples and by the observations in Remark~\ref{rem:CIsvsCEs}, it suffices to
  consider only concept inclusions.

  Let $C \sqsubseteq D$ be a tautological \Lmc concept inclusion and let
  $r\in \sig{C \sqsubseteq D} \cap \NR$. Assume towards a contradiction that the
  collection of pointed examples $(P,N)$ is a finite characterization of
  $C \sqsubseteq D$ w.r.t.\ \Lmc concept inclusions. Since $C \sqsubseteq D$ is
  a tautology, we must have $N = \emptyset$.

  Then $P \neq \emptyset$, since otherwise every $\Lmc$ concept inclusion fits
  $(P,N)$. Let $n=\max\{ |\Delta^\Imc| \mid (\Imc,d) \in P \}$. We argue that
  the non-tautological concept inclusion
  $\exists r^{n}. \top \sqsubseteq \exists r^{n+1}. \top$ fits $P$, obtaining a
  contradiction.

  Take any $(\Imc,d) \in P$. If $d \in (\exists r^n.\top)^\Imc$, then this must
  be witnessed by a cyclic path in \Imc starting at $d$, and thus
  $d \in (\exists r^{n+1} . \top)^\Imc$.
\end{proof}

\equivalencespointedsimple*

\begin{proof}
  By Remark~\ref{rem:CIsvsCEs}, it suffices to consider concept equivalences.
  Thus, let $C \equiv D$ be a non-tautological \Lmc concept equivalence. Let
  $X = \{C,D\} \cup \frontier{\Lmc}{C} \cup \frontier{\Lmc}{D}$. Then set
  \begin{align*}
    P &= \{(\Imc_E,a_E)\mid E\in X, (\Imc_E,a_E)\models^p C\equiv D\},\\
    N &= \{(\Imc_E,a_E)\mid E\in X, (\Imc_E,a_E)\not\models^p C\equiv D\}.
  \end{align*}
  By construction of $(P, N)$, $C\equiv D$ fits $(P,N)$.

  Now let $C'\equiv D'$ be an $\Lmc$ concept equivalence that fits $(P,N)$.
  Since $C\equiv D$ is non-tautological, we may swap $C$ and $D$ and assume that
  \[
    \not\models C\sqsubseteq D.
  \]
  Then $(\Imc_C,a_C)\in N$. Hence, exactly one of $\models C\sqsubseteq C'$ and
  $\models C\sqsubseteq D'$ holds. By swapping $C'$ and $D'$ if necessary, we
  may assume that
  \[
    \models C\sqsubseteq C' \qquad\text{and}\qquad \not\models C\sqsubseteq D'.
  \]

  We show that $\models C'\sqsubseteq C$. For contradiction assume otherwise. By
  the properties of frontiers, there exists some $F\in\frontier{\Lmc}{C}$ such
  that $\models F\sqsubseteq C'$. Since $\models C\sqsubseteq F$ and
  $\not\models C\sqsubseteq D$, we have $\not\models F\sqsubseteq D$. Moreover,
  $\not\models F\sqsubseteq C$ by the definition of frontiers. Thus
  $(\Imc_F,a_F)\in P$. Since $C'\equiv D'$ fits $P$ and
  $\models F\sqsubseteq C'$, we obtain $\models F\sqsubseteq D'$. Together with
  $\models C\sqsubseteq F$, this yields $\models C\sqsubseteq D'$, a
  contradiction. Hence,
  \[
    \models C\equiv C'.
  \]

  We next show that $\models D\sqsubseteq D'$. Assume otherwise. Then
  $a_D \notin D'^{\Imc_D}$. If $(\Imc_D, a_D)\in P$, then $a_D \in C^{\Imc_D}$,
  and since $\models C \equiv C'$, also $a_D \in C'^{\Imc_D}$. This contradicts
  that $C' \equiv D'$ fits $P$. If on the other hand $(\Imc_D, a_D)\in N$, then
  $a_D \notin C^{\Imc_D}$ and as $\models C \equiv C'$,
  $a_D \notin C'^{\Imc_D}$, contradicting that $C' \equiv D'$ fits $(P, N)$.
  Therefore,
  \[
    \models D\sqsubseteq D'.
  \]

  It remains to show that $\models D' \sqsubseteq D$. Assume towards a
  contradiction that $\not\models D'\sqsubseteq D$. Then there exists some
  $F\in\frontier{\Lmc}{D}$ such that $\models F\sqsubseteq D'$. Then
  $a_F \in D'^{\Imc_F}$. By properties of frontiers, $a_F \notin D^{\Imc_F}$.
  Since $\models C \equiv C'$, $a_F \in C^{\Imc_F} \iff a_F \in C'^{\Imc_F}$.
  Consequently $(\Imc_F,a_F) \models^p C \equiv D$ if and only if
  $(\Imc_F,a_F) \not\models^p C' \equiv D'$. Since $(\Imc_F,a_F)$ is either a
  positive or a negative example, this contradicts that $C'\equiv D'$ fits
  $(P,N)$. Thus
  \[
    \models D\equiv D'.
  \]
  It follows that $C'\equiv D'$ is equivalent to $C\equiv D$.

  Every example in $(P,N)$ is the canonical pointed tree model of a concept, and
  thus a tree example. Such a model, as well as its classification into $P$ or
  $N$, can be computed from the concept in polynomial time. Since, by
  Lemma~\ref{lem:frontierpolytime}, the frontiers can be computed in polynomial
  time, so can $(P,N)$.
\end{proof}

To show Theorem~\ref{thm: el cis non pointed}, we first show the following
lemma, which bounds the size of countermodels.

\begin{lemma}\label{lem: el ci bounded countermodel}
  Let $C$, $D$, $D'$ be $\EL$ concepts such that
  $C \sqsubseteq D' \not \models C \sqsubseteq D$ and
  $\sig{C \sqsubseteq D'} \subseteq \sig{C \sqsubseteq D}$. Then, there exists
  an interpretation $\Imc$ such that
  $|\Delta^\Imc| \leq 2^{|\subconcepts{C \sqsubseteq D}|}$, $\Imc$ interprets
  only symbols in $\sig{C \sqsubseteq D}$ as non-empty,
  $\Imc \models C \sqsubseteq D'$, and $\Imc \not \models C \sqsubseteq D$.
\end{lemma}

\begin{proof}
  Let $C$, $D$, and $D'$ be $\EL$ concepts such that
  $C \sqsubseteq D' \not \models C \sqsubseteq D$. Then, there exists an
  interpretation $\Jmc$ such that $\Jmc \models C \sqsubseteq D'$ and
  $\Jmc \not \models C \sqsubseteq D$. We show how the desired interpretation
  $\Imc$ of bounded size can be obtained from $\Jmc$ via a standard filtration
  construction. As $\sig{C \sqsubseteq D'} \subseteq \sig{C \sqsubseteq D}$, we
  may assume without loss of generality that only concept and role names in
  $\sig{C \sqsubseteq D}$ have a non-empty extension in $\Jmc$.

  Let $S = \subconcepts{C \sqsubseteq D}$. The \emph{$S$-type $\mn{tp}_S(a)$} of
  an element $a \in \Delta^\Jmc$ is the set
  \(
    \{ E \in S \mid a \in E^\Jmc \}.
  \)
  Now define the interpretation $\Imc$ as follows.
  \begin{align*}
    \Delta^\Imc &= \{ \mn{tp}_S(a) \mid a \in \Delta^\Jmc \}\\
    A^\Imc      &= \{ \mn{tp}_S(a) \mid a \in A^\Jmc\}\\
    r^\Imc      &= \{ (\mn{tp}_S(a), \mn{tp}_S(b)) \mid (a, b) \in r^\Jmc \},
  \end{align*}
  for all $A \in \NC$ and $r \in \NR$. We show that the constructed
  interpretation $\Imc$ has the following properties:
  \begin{enumerate}
    \item for all $E \in S$ and $a \in \Delta^\Jmc$, $\mn{tp}_S(a) \in E^\Imc$
          if and only if $a \in E^\Jmc$,
    \item for all $a \in \Delta^\Jmc$,
          $(\Jmc, a) \preceq_\EL (\Imc, \mn{tp}_S(a))$.
  \end{enumerate}

  We show Property~1 via induction on the structure of $E$. If $E=\top$, then
  the claim is immediate since $\top^\Imc=\Delta^\Imc$ and
  $\top^\Jmc=\Delta^\Jmc$. If $E$ is a concept name, then the property holds by
  construction of $\Imc$. If $E$ is a conjunction $E_1 \sqcap E_2$, then the
  property follows from the induction hypothesis and semantics of $\sqcap$. If
  $E$ is an existential restriction $\exists r.F$, first let
  $a \in (\exists r.F)^\Jmc$. Then, there is a $b \in F^\Jmc$ with
  $(a, b) \in r^\Jmc$. By construction of $\Imc$,
  $(\mn{tp}_S(a), \mn{tp}_S(b)) \in r^\Imc$. The induction hypothesis yields
  $\mn{tp}_S(b) \in F^\Imc$. Hence, $\mn{tp}_S(a) \in (\exists r.F)^\Imc$.
  Second, let $\mn{tp}_S(a) \in (\exists r.F)^\Imc$. Then, there is a
  $t \in F^\Imc$ with $(\mn{tp}_S(a), t) \in r^{\Imc}$. By construction of
  $\Imc$, there are $a',b \in \Delta^\Jmc$ such that
  $\mn{tp}_S(a') = \mn{tp}_S(a)$, $\mn{tp}_S(b) = t$, and $(a', b) \in r^\Jmc$.
  The induction hypothesis yields $b \in F^\Jmc$. Hence,
  $a' \in (\exists r.F)^\Jmc$. Since $\exists r.F\in S$ and
  $\mn{tp}_S(a')=\mn{tp}_S(a)$, it follows that $a\in(\exists r.F)^\Jmc$.

  \smallskip

  For Property~2, it suffices to show that the relation
  \[
    Z = \{ (a, \mn{tp}_S(a)) \mid a \in \Delta^\Jmc\}
  \]
  is an $\EL$ simulation from $\Jmc$ to $\Imc$. Let $(a, \mn{tp}_S(a)) \in Z$.
  If $a \in A^{\Jmc}$, then $\mn{tp}_S(a) \in A^{\Imc}$ by construction of
  $\Imc$. If there is some $b \in \Delta^\Jmc$ with $(a, b) \in r^\Jmc$, then
  $(\mn{tp}_S(a), \mn{tp}_S(b)) \in r^\Imc$ by construction of $\Imc$ and
  $(b, \mn{tp}_S(b)) \in Z$ by construction of $Z$.

  \smallskip

  We now use these two properties to show that $\Imc$ satisfies the conditions
  in the lemma. Since $\mn{tp}_S(a) \subseteq \subconcepts{C \sqsubseteq D}$ for
  all $a \in \Delta^\Jmc$,
  $|\Delta^\Imc| \leq 2^{|\subconcepts{C \sqsubseteq D}|}$.

  To show $\Imc \models C \sqsubseteq D'$, let $t \in \Delta^\Imc$ with
  $t \in C^\Imc$. Then $t = \mn{tp}_S(a)$ for some $a \in \Delta^\Jmc$. As
  $C \in S$, by Property~1 of $\Imc$, $a \in C^\Jmc$. Since
  $\Jmc \models C \sqsubseteq D'$, also $a \in D'^\Jmc$. By Property~2 of
  $\Imc$, $(\Jmc, a) \preceq_\EL (\Imc, t)$, and
  Lemma~\ref{lem: simulation and concept} implies that $t \in D'^\Imc$, as
  desired.

  For $\Imc \not \models C \sqsubseteq D$, let $a \in \Delta^\Jmc$ with
  $a \in C^\Jmc$ and $a \notin D^\Jmc$. Such an $a$ exists as
  $\Jmc \not \models C \sqsubseteq D$. Since $C, D \in S$, it follows via
  Property~1 of $\Imc$ that $\mn{tp}_S(a) \in C^\Imc$ and
  $\mn{tp}_S(a) \notin D^\Imc$. Hence, $\Imc \not \models C \sqsubseteq D$.
\end{proof}

\elcisnonpointed*

\begin{proof}
  Let $C \sqsubseteq D$ be a non-tautological $\EL$ concept inclusion and let
  $k = 2^{|\subconcepts{C \sqsubseteq D}|}$. Choose a set $\Gamma$ of
  interpretations satisfying the following three conditions:
  \begin{enumerate}
    \item every $\Imc\in\Gamma$ satisfies $|\Delta^\Imc| \leq k$,
          $A^\Imc = \emptyset$ for all
          $A \in \NC \setminus \sig{C \sqsubseteq D}$ and $r^\Imc = \emptyset$
          for all $r \in \NR \setminus \sig{C \sqsubseteq D}$;
    \item if $\Imc,\Jmc \in \Gamma$ are distinct, then $\Imc$ and $\Jmc$ are
          non-isomorphic;
    \item for every $\Imc$ satisfying Condition~1, there is a $\Jmc\in \Gamma$
          such that $\Imc$ and $\Jmc$ are isomorphic.
  \end{enumerate}
  Then $\Gamma$ is finite because there are only finitely many pairwise
  non-isomorphic interpretations of bounded size that interpret only symbols
  from a finite signature as non-empty. Set
  \begin{align*}
    P &= \{ \Imc_{C, \{C \sqsubseteq D\}} \} \cup \{ \Imc_F \mid F \in \frontier{\EL}{C} \} \cup {} \\
      & \phantom{{}={}} \{ \Imc_F \mid \exists r.F \in \subconcepts{C} \},\\
    N &= \{ \Imc \in \Gamma \mid \Imc \not \models C \sqsubseteq D\}.
  \end{align*}
  We show that $(P, N)$ is a finite characterization of $C \sqsubseteq D$.

  First, we show that $C \sqsubseteq D$ fits $(P, N)$. We begin with the
  positive examples. Since $\Imc_{C, \{C \sqsubseteq D\}}$ is the compact
  canonical model of $C$ and $\{C \sqsubseteq D\}$,
  $\Imc_{C, \{C \sqsubseteq D\}} \models C \sqsubseteq D$ follows directly. For
  $\Imc_F$ with $F \in \frontier{\EL}{C}$, the properties of frontiers imply
  that $\not \models F \sqsubseteq C$. Hence, $a_F \notin C^{\Imc_F}$. Now let
  $a\in\Delta^{\Imc_F}\setminus\{a_F\}$. By the construction of canonical tree
  models, the subtree of $\Imc_F$ rooted at $a$ is isomorphic to $(\Imc_E, a_E)$
  for some $\exists r.E$ in $\subconcepts{F}$. In particular,
  $\rd{E}<\rd{F}\leq\rd{C}$. Thus $a\notin C^{\Imc_F}$. Consequently,
  $C^{\Imc_F}=\emptyset$, and therefore $\Imc_F\models C\sqsubseteq D$. For
  $\Imc_F$ with $\exists r.F \in \subconcepts{C}$ and $C \neq F$ it holds that
  $\rd{F} < \rd{C}$. Hence, there is no $a \in \Delta^{\Imc_F}$ with
  $a \in C^{\Imc_F}$ and thus $\Imc_F \models C \sqsubseteq D$. We continue with
  the negative examples. They satisfy $\Imc \not \models C \sqsubseteq D$ by
  construction of $N$.

  Next, we show that every $\EL$ concept inclusion $C' \sqsubseteq D'$ that fits
  $(P, N)$ is equivalent to $C \sqsubseteq D$. For this, it is important to note
  that $\Imc_C$ satisfies Condition~1 of $\Gamma$, hence there is some $\Imc$ in
  $\Gamma$ that is isomorphic to $\Imc_C$. Assume without loss of generality
  that $\Imc_C \in \Gamma$. Since $C \sqsubseteq D$ is not tautological,
  $\Imc_C \not \models C \sqsubseteq D$, and thus $\Imc_C \in N$.

  Now assume that $C' \sqsubseteq D'$ is an \EL concept inclusion that fits
  $(P,N)$. We first argue that $\models C \equiv C'$. Consider $\Imc_C$ and
  assume towards a contradiction that there is some
  $a \in \Delta^{\Imc_C} \setminus \{a_C\}$ with $a \in C'^{\Imc_C}$ and
  $a \notin D'^{\Imc_C}$. Then the subtree of $\Imc_C$ rooted at $a$ is
  isomorphic to $(\Imc_F, a_F)$ for some $\exists r.F$ in $\subconcepts{C}$.
  Since for all $\exists r.F \in \subconcepts{C}$, $\Imc_F$ is a positive
  example, we have $\Imc_F \models C' \sqsubseteq D'$ and thus
  $a_F \notin C'^{\Imc_F}$ or $a_F\in D'^{\Imc_F}$. However, this contradicts
  $a \in C'^{\Imc_C}$ and $a \notin D'^{\Imc_C}$. As $\Imc_C$ is a negative
  example, it then follows that $a_C \in C'^{\Imc_C}$ and
  $a_C \notin D'^{\Imc_C}$. Hence, $\models C \sqsubseteq C'$. Assume for
  contradiction that $\not \models C' \sqsubseteq C$. Then, there is an
  $F \in \frontier{\EL}{C}$ such that $\models F \sqsubseteq C'$. As $\Imc_F$ is
  a positive example, it must be the case that $a_F \in D'^{\Imc_F}$ and hence
  $\models F \sqsubseteq D'$. As by properties of frontiers
  $\models C \sqsubseteq F$, it follows that $\models C \sqsubseteq D'$. Thus,
  $a_C \in D'^{\Imc_C}$, a contradiction. Therefore, $\models C \equiv C'$.

  The concept inclusion $C' \sqsubseteq D'$ is thus equivalent to
  $C \sqsubseteq D'$. We continue to show that $C \sqsubseteq D$ and
  $C \sqsubseteq D'$ are equivalent. First, as $\Imc_{C, \{C \sqsubseteq D\}}$
  is a positive example, and $a_C \in C^{\Imc_{C, \{C \sqsubseteq D\}}}$ by
  construction of $\Imc_{C, \{C \sqsubseteq D\}}$, it follows that
  $a_C \in D'^{\Imc_{C, \{C \sqsubseteq D\}}}$. Using
  Lemma~\ref{lem: tbox model entailment}, it follows that
  $C \sqsubseteq D \models C \sqsubseteq D'$. Assume now to the contrary of what
  we aim to show that $C \sqsubseteq D' \not \models C \sqsubseteq D$. Then, by
  Lemma~\ref{lem: el ci bounded countermodel}, there exists an interpretation
  $\Imc$ with $|\Delta^\Imc| \leq 2^{|\subconcepts{C \sqsubseteq D}|}$ and
  $\Imc \models C \sqsubseteq D'$ and $\Imc \not\models C \sqsubseteq D$. Assume
  without loss of generality that $\Imc \in \Gamma$. Then $\Imc \in N$ by
  definition of $N$. However, $\Imc \models C \sqsubseteq D'$ contradicts that
  $C \sqsubseteq D'$ fits $N$. Hence $C \sqsubseteq D' \models C \sqsubseteq D$.

  \medskip

  It remains to show that $(P, N)$ can be computed in double-exponential time.
  The positive examples can be computed in polynomial time. Since $k$ is
  exponential in $\Vert C\sqsubseteq D \Vert$, each interpretation of size at
  most $k$ that interprets only elements from $\sig{C \sqsubseteq D}$ as
  non-empty has an encoding of size polynomial in $k$. Up to isomorphism, there
  are at most $2^{O(k^2\cdot |\sig{C\sqsubseteq D}|)}$ such interpretations.
  Thus, $N$, and hence $(P,N)$, can be computed in double-exponential time in
  $\Vert C\sqsubseteq D \Vert$.
\end{proof}

\elicinonpointed*

\begin{proof}
  We first prove Point~1. Assume towards a contradiction that there is a
  collection of non-pointed examples $(P, N)$ that characterizes
  $A \equiv \exists r.A$ w.r.t.\ \EL concept equivalences. Consider the concept
  equivalences $A \equiv \exists r^i.A$ for all $i \geq 2$. As
  $A \equiv \exists r.A \models A \equiv \exists r^i.A$ for every $i \geq 2$,
  the positive examples in $P$ are also models of all these concept
  equivalences. But as $A \equiv \exists r^i.A \not\models A \equiv \exists r.A$
  for any $i \geq 2$, there must be, for every $i \geq 2$, a negative example
  $\Imc \in N$ such that $\Imc \models A \equiv \exists r^i.A$. Since $N$ is
  finite and there are infinitely many prime numbers, there must in fact be a
  single $\Imc \in N$ such that
  \begin{description}

    \item[$(*)$] $\Imc\models A \equiv \exists r^p.A$ for infinitely many prime
                 numbers $p$.

  \end{description}
  To obtain a contradiction, it suffices to show that this is not possible.

  Let $\Imc$ be a negative example that satisfies ($*$). Since $\Imc$ is a
  negative example, we have $\Imc \not \models A \equiv \exists r.A$. Choose two
  distinct primes $p_1,p_2$ such that $\Imc \models A \equiv \exists r^{p_i}.A$
  for $i \in \{1,2\}$. For any element $a \in \Delta^\Imc$, define
  \[
    D_a = \{ i \in \mathbb{N} \mid a \in (\exists r^i.A)^\Imc\}.
  \]
  Now, as $\Imc \not \models A \equiv \exists r.A$, there must be an element
  $a \in \Delta^{\Imc}$ such that
  \begin{enumerate}
    \item $a \in A^\Imc$ and $a \notin (\exists r.A)^\Imc$ or
    \item $a \notin A^\Imc$ and $a \in (\exists r.A)^\Imc$.
  \end{enumerate}

  In Case~1, it must be that $k_1 p_1 + k_2 p_2 \in D_a$ for all
  $k_1, k_2 \geq 0$. As $p_1$ and $p_2$ are coprime, the Frobenius number
  exists~\cite{ramires2005frobenius, kapetanakis2023coin}. It is
  $p_1 p_2 - p_1 - p_2$ and satisfies the property that $i \in D_a$ for all
  $i > p_1 p_2 - p_1 - p_2$. Thus, for every $i > p_1 p_2 - p_1 - p_2$, there
  must be an $r$-successor $b$ of $a$ such that $i - 1 \in D_b$. However, since
  $a \notin (\exists r.A)^\Imc$, it follows that $b \notin A^\Imc$. Thus,
  $\Imc \not \models A \equiv \exists r^{(i - 1)}.A$ for all
  $i > p_1 p_2 - p_1 - p_2$. This contradicts the fact that $\Imc$
  satisfies~($*$).

  In Case~2, there must be an $r$-successor $b$ of $a$ such that $b \in A^\Imc$.
  Then we can argue similarly to Case~1 that $i \in D_b$ for every
  $i > p_1 p_2 - p_1 - p_2$. Thus, $i + 1 \in D_a$ for every
  $i > p_1 p_2 - p_1 - p_2$, and hence
  $\Imc \not \models A \equiv \exists r^{(i + 1)}.A$ for all
  $i > p_1 p_2 - p_1 - p_2$. This is again a contradiction to $\Imc$
  satisfying~($*$).

  Note that at no point is the finiteness of $\Imc$ assumed. Hence the same
  proof also shows that $A \equiv \exists r.A$ is not finitely characterizable
  by finite sets of potentially infinite interpretations.

  \medskip

  Next we show Point~2. Assume towards a contradiction that there exists a
  collection of non-pointed examples $(P,N)$ that is a finite characterization
  of $\top \sqsubseteq \exists r. \top$ w.r.t.\ \ELI concept inclusions. Let
  $k = \max \{|\Delta^\Imc| \mid \Imc\in P\}$ if $P \neq \emptyset$ and
  otherwise set $k = 1$.

  We show that the concept inclusion
  $\top \sqsubseteq \exists r^k. \exists {(r^-)}^{k+1}. \top$ also fits $(P,N)$.
  It fits $N$ because $\top \sqsubseteq \exists r^k. \exists {(r^-)}^{k+1}. \top
  \models \top \sqsubseteq \exists r. \top$. For the positive examples, let
  $\Imc \in P$ and $a_0\in \Delta^\Imc$. Then
  $a_0 \in (\exists r^{k}. \top)^\Imc$ because
  $\top \sqsubseteq \exists r. \top \models \top \sqsubseteq \exists r^n. \top$
  for all $n \geq 1$. Hence there are $a_1,\ldots,a_k$ such that
  $(a_0,a_1)\in r^\Imc, \ldots, (a_{k-1},a_k)\in r^\Imc$. As
  $|\Delta^\Imc| \leq k$, there must be some $a_i = a_j$ with
  $0 \leq i < j \leq k$, so the $r$-path $(a_0,a_1), \ldots, (a_{k-1},a_k)$
  contains a cycle. Starting at $a_k$, we can follow the path backwards to $a_j$
  and then traverse the cycle backwards repeatedly. This yields an $r^-$-path of
  arbitrary length from $a_k$, and in particular one of length $k+1$. Hence,
  $a_k \in (\exists {(r^-)}^{k+1}. \top)^\Imc$ and thus
  $a_0\in (\exists r^k. \exists {(r^-)}^{k+1}. \top)^\Imc$. Then
  $\Imc \models \top \sqsubseteq \exists r^k. \exists {(r^-)}^{k+1}. \top$, as
  required.

  However, the two concept inclusions are not equivalent. Consider $\Jmc$ with
  $\Delta^\Jmc = \{b_0,\ldots,b_{k+1}\}$ and
  $r^\Jmc = \{(b_i,b_{i+1}) \mid 0 \leq i \leq k\} \cup \{(b_{k+1},b_{k+1})\}$.
  Clearly $\Jmc \models \top \sqsubseteq \exists r. \top$ but
  $b_0\not\in (\exists r^k. \exists {(r^-)}^{k+1}. \top)^\Jmc$ and therefore
  $\Jmc \not\models \top \sqsubseteq \exists r^k. \exists {(r^-)}^{k+1}. \top$.
\end{proof}

\acyclicequivalences*

\begin{proof}
  \label{proofofacyclicequivalences}
  By Remark~\ref{rem:CIsvsCEs} and the observation that every semantically
  acyclic concept inclusion $C\sqsubseteq D$ is equivalent to the semantically
  acyclic concept equivalence $C\equiv C\sqcap D$, it suffices to consider
  concept equivalences. Let $C\equiv D$ be a non-tautological semantically
  acyclic $\EL$ concept equivalence. Set
  \begin{align*}
    X &= \{C,D\}\cup\frontier{\EL}{C}\cup\frontier{\EL}{D},\\
    P &= \{(\Imc_E,a_E)\mid E\in X,\ (\Imc_E,a_E)\models^p C\equiv D\},\\
    N &= \{(\Imc_E,a_E)\mid E\in X,\ (\Imc_E,a_E)\not\models^p C\equiv D\}.
  \end{align*}
  By Theorem~\ref{thm: pointed chara of equivalences}, $(P,N)$ is a finite
  characterization of $C\equiv D$ by pointed tree examples. Define
  \begin{align*}
    P' &= \{\Imc_E\mid(\Imc_E,a_E)\in P\} \cup\{\Imc_{C\sqcap D}\},\\
    N' &= \{\Imc_E\mid(\Imc_E,a_E)\in N\}.
  \end{align*}

  We use the following properties of canonical pointed tree models and
  frontiers. For every $\EL$ concept $E$:
  \begin{enumerate}[label=(\roman*)]
    \item for every $a\in\Delta^{\Imc_E}\setminus\{a_E\}$, there is some
          $\exists r.F\in\subconcepts{E}$ such that, for every $\EL$ concept
          $G$, $a\in G^{\Imc_E}$ iff $\models F\sqsubseteq G$;
    \item for every $\exists r.F\in\subconcepts{E}$, there is some
          $a\in\Delta^{\Imc_E}\setminus\{a_E\}$ such that, for every $\EL$
          concept $G$, $a\in G^{\Imc_E}$ iff $\models F\sqsubseteq G$;
    \item for every $F\in\frontier{\EL}{E}$ and $\exists r.G\in\subconcepts{F}$,
          there is some $\exists r.G'\in\subconcepts{E}$ such that
          $\models G'\sqsubseteq G$.
  \end{enumerate}
  Properties~(i) and~(ii) follow directly from the construction of canonical
  pointed tree models, and Property~(iii) follows by induction on the
  construction of frontiers. We also use the standard fact that $\rd{F}<\rd{E}$
  implies $\not\models F\sqsubseteq E$ for all $\EL$ concepts $E$ and $F$.

  We first show that $C\equiv D$ fits $(P',N')$. Let $\Imc_E\in N'$. Then
  $(\Imc_E,a_E)\in N$, and thus $(\Imc_E,a_E)\not\models^p C\equiv D$.
  Consequently, $\Imc_E\not\models C\equiv D$.

  Now let $\Imc_E\in P'$ with $(\Imc_E,a_E)\in P$. By construction,
  $(\Imc_E,a_E)\models^p C\equiv D$. It remains to show that $C$ and $D$ have
  the same extension at every non-root element of $\Imc_E$.

  First suppose that $E=C$ or $E\in\frontier{\EL}{C}$, and let
  $a\in\Delta^{\Imc_E}\setminus\{a_E\}$. By Property~(i), there is some
  $\exists r.F\in\subconcepts{E}$ such that $a\in G^{\Imc_E}$ iff
  $\models F\sqsubseteq G$ for every $\EL$ concept $G$. If $E=C$, set $F'=F$. If
  $E\in\frontier{\EL}{C}$, Property~(iii) yields some
  $\exists r.F'\in\subconcepts{C}$ with $\models F'\sqsubseteq F$.

  Since $\rd{F'}<\rd{C}$, we have $\not\models F'\sqsubseteq C$. Moreover, since
  $D\sqsubseteq C$ is semantically acyclic and $\exists r.F'\in\subconcepts{C}$,
  we have $\not\models F'\sqsubseteq D$. From $\models F'\sqsubseteq F$, it
  follows that $\not\models F\sqsubseteq C$ and $\not\models F\sqsubseteq D$.
  Hence $a\notin C^{\Imc_E}$ and $a\notin D^{\Imc_E}$.

  The case where $E=D$ or $E\in\frontier{\EL}{D}$ is symmetric, using the
  semantic acyclicity of $C\sqsubseteq D$. Thus $\Imc_E\models C\equiv D$ for
  every $\Imc_E\in P'$ arising from a pointed positive example.

  It remains to consider $\Imc_{C\sqcap D}$. By the definition of canonical
  models $a_{C\sqcap D}\in C^{\Imc_{C\sqcap D}} \cap D^{\Imc_{C\sqcap D}}$. Let
  $a\in\Delta^{\Imc_{C\sqcap D}}\setminus\{a_{C\sqcap D}\}$. By Property~(i),
  there is some $\exists r.F\in\subconcepts{C\sqcap D}$ such that
  $a\in G^{\Imc_{C\sqcap D}}$ iff $\models F\sqsubseteq G$ for every $\EL$
  concept $G$.

  If $\exists r.F\in\subconcepts{C}$, then $\rd{F}<\rd{C}$ yields
  $\not\models F\sqsubseteq C$, and the semantic acyclicity of $D\sqsubseteq C$
  yields $\not\models F\sqsubseteq D$. If $\exists r.F\in\subconcepts{D}$, the
  argument is symmetric. Hence $a\notin C^{\Imc_{C\sqcap D}}$ and
  $a\notin D^{\Imc_{C\sqcap D}}$. Therefore $\Imc_{C\sqcap D}\models C\equiv D$,
  and $C\equiv D$ fits $(P',N')$.

  \smallskip

  Now let $C'\equiv D'$ be an $\EL$ concept equivalence that fits $(P',N')$. We
  show that it also fits the pointed characterization $(P,N)$.

  Let $(\Imc_E,a_E)\in P$. Then $\Imc_E\in P'$, and therefore
  $\Imc_E\models C'\equiv D'$. In particular,
  $(\Imc_E,a_E)\models^p C'\equiv D'$.

  Since $C\equiv D$ is non-tautological, we may swap $C$ and $D$ and assume that
  $\not\models C\sqsubseteq D$. Then $(\Imc_C,a_C)\in N$, and thus
  $\Imc_C\in N'$. Since $C'\equiv D'$ fits $N'$, there is some
  $a\in\Delta^{\Imc_C}$ with $(\Imc_C,a)\not\models^p C'\equiv D'$.

  We claim that $a=a_C$. Assume otherwise. By Property~(i), there is some
  $\exists r.F\in\subconcepts{C}$ with $a\in G^{\Imc_C}$ iff
  $\models F \sqsubseteq G$ for every \EL concept $G$. Since
  $\exists r.F\in\subconcepts{C\sqcap D}$, Property~(ii) yields some
  $b\in\Delta^{\Imc_{C\sqcap D}}\setminus\{a_{C\sqcap D}\}$ that satisfies
  exactly the same $\EL$ concepts as $a$. It follows that
  $(\Imc_{C\sqcap D},b)\not\models^p C'\equiv D'$, contradicting
  $\Imc_{C\sqcap D}\in P'$. Hence $(\Imc_C,a_C)\not\models^p C'\equiv D'$.

  Consequently, exactly one of $\models C\sqsubseteq C'$ and
  $\models C\sqsubseteq D'$ holds. By swapping $C'$ and $D'$ if necessary, we
  may assume that $\models C\sqsubseteq C'$ and $\not\models C\sqsubseteq D'$.

  We show that $\models C'\sqsubseteq C$. Assume otherwise. By the properties of
  frontiers, there is some $F\in\frontier{\EL}{C}$ such that
  $\models F\sqsubseteq C'$. Since $\models C\sqsubseteq F$ and
  $\not\models C\sqsubseteq D$, we have $\not\models F\sqsubseteq D$. Moreover,
  $\not\models F\sqsubseteq C$ by the definition of frontiers. Thus
  $(\Imc_F,a_F)\models^p C\equiv D$, and hence $\Imc_F\in P'$.

  Since $\Imc_F\models C'\equiv D'$ and $a_F\in C'^{\Imc_F}$, we obtain
  $a_F\in D'^{\Imc_F}$ and therefore $\models F\sqsubseteq D'$. Together with
  $\models C\sqsubseteq F$, this yields $\models C\sqsubseteq D'$, a
  contradiction. Hence $\models C\equiv C'$.

  It remains to show that every pointed negative example is violated at its
  distinguished point by $C'\equiv D'$. Since $\not\models C\sqsubseteq D$,
  every $F\in\frontier{\EL}{C}$ satisfies $(\Imc_F,a_F)\models^p C\equiv D$.
  Indeed, $\not\models F\sqsubseteq C$, and $\models F\sqsubseteq D$ would imply
  $\models C\sqsubseteq D$ because $\models C\sqsubseteq F$. Thus every element
  of $N$ is of the form $(\Imc_C,a_C)$, $(\Imc_D,a_D)$, or $(\Imc_E,a_E)$ for
  some $E\in\frontier{\EL}{D}$.

  The case $(\Imc_C,a_C)$ has already been established. Now suppose that
  $(\Imc_D,a_D)\in N$. Since $\Imc_D\in N'$, there is some $a\in\Delta^{\Imc_D}$
  such that $(\Imc_D,a)\not\models^p C'\equiv D'$. If $a\neq a_D$, then
  Property~(i) yields some $\exists r.F\in\subconcepts{D}$ characterizing the
  concepts satisfied at $a$. By Property~(ii), there is a non-root element of
  $\Imc_{C\sqcap D}$ satisfying exactly the same $\EL$ concepts as $a$. This
  contradicts $\Imc_{C\sqcap D}\models C'\equiv D'$. Therefore $a=a_D$, and
  $(\Imc_D,a_D)\not\models^p C'\equiv D'$.

  Finally, let $(\Imc_E,a_E)\in N$ with $E\in\frontier{\EL}{D}$. Since
  $\Imc_E\in N'$, there is some $b\in\Delta^{\Imc_E}$ such that
  $(\Imc_E,b)\not\models^p C'\equiv D'$. Assume towards a contradiction that
  $b\neq a_E$. By Property~(i), there is some $\exists r.F\in\subconcepts{E}$
  such that $b\in G^{\Imc_E}$ iff $\models F\sqsubseteq G$ for every $\EL$
  concept $G$. By Property~(iii), there is some $\exists r.F'\in\subconcepts{D}$
  with $\models F'\sqsubseteq F$.

  Since $\rd{F'}<\rd{D}$, we have $\not\models F'\sqsubseteq D$. Since
  $C\sqsubseteq D$ is semantically acyclic, also $\not\models F'\sqsubseteq C$.
  It follows that $\not\models F\sqsubseteq C$ and $\not\models F\sqsubseteq D$,
  and hence $b\notin C^{\Imc_E}$ and $b\notin D^{\Imc_E}$. Since
  $\models C\equiv C'$, also $b\notin C'^{\Imc_E}$. As
  $(\Imc_E,b) \not\models^p C'\equiv D'$, it follows that $b\in D'^{\Imc_E}$,
  and therefore $\models F\sqsubseteq D'$. Together with
  $\models F'\sqsubseteq F$, this yields $\models F'\sqsubseteq D'$.

  Since $\exists r.F'\in\subconcepts{D}\subseteq \subconcepts{C\sqcap D}$,
  Property~(ii) yields some
  $c\in\Delta^{\Imc_{C\sqcap D}}\setminus\{a_{C\sqcap D}\}$ such that
  $c\in G^{\Imc_{C\sqcap D}}$ iff $\models F'\sqsubseteq G$ for every $\EL$
  concept $G$. In particular, $c\in D'^{\Imc_{C\sqcap D}}$. Since
  $\Imc_{C\sqcap D}\models C'\equiv D'$, also $c\in C'^{\Imc_{C\sqcap D}}$, and
  thus $\models F'\sqsubseteq C'$. Using $\models C'\equiv C$, we obtain
  $\models F'\sqsubseteq C$, which contradicts the semantic acyclicity of
  $C\sqsubseteq D$. Hence $b=a_E$, and $(\Imc_E,a_E)\not\models^p C'\equiv D'$.

  We have shown that $C'\equiv D'$ fits $(P,N)$. Since $(P,N)$ characterizes
  $C\equiv D$ by Theorem~\ref{thm: pointed chara of equivalences}, it follows
  that $C'\equiv D'$ is equivalent to $C\equiv D$. Hence $(P',N')$ is a finite
  characterization of $C\equiv D$.

  Finally, by the construction in the proof of
  Theorem~\ref{thm: pointed chara of equivalences}, $(P,N)$ can be computed in
  polynomial time. Forgetting the distinguished points and constructing
  $\Imc_{C\sqcap D}$ also take polynomial time. Thus $(P',N')$ consists of
  non-pointed tree examples and can be computed in polynomial time.
\end{proof}

\section*{Proofs of Section~\ref{sec: ontologies}}

\unrestrictedontologiespointed*

\begin{proof}
  By Lemma~\ref{lem:nonpointed2pointed} it suffices to prove that
  $\{A \sqsubseteq \exists r. \top\}$ is not finitely characterizable by pointed
  examples. Let $\Omc = \{A \sqsubseteq \exists r.\top\}$. Assume, contrary to
  what we aim to show, that $(P, N)$ is a collection of pointed examples that
  finitely characterizes $\Omc$.

  For every example $(\Imc,a)\in P$, either the length of outgoing $r$-paths
  starting in $a$ is bounded by some $n\geq 0$, or $(\Imc,a)$ satisfies
  $a\in (\exists r^n. \top)^\Imc$ for all $n\in\mathbb{N}$. Let $n\in\mathbb{N}$
  be minimal such that all $(\Imc,a)\in P$ satisfy
  $a\in (\exists r^{n+1}. \top)^\Imc$ or $a\not\in (\exists r^n. \top)^\Imc$.
  Then
  $\Omc' = \Omc \cup \{\exists r^n. \top \sqsubseteq \exists r^{n+1}. \top\}$
  also fits $(P, N)$ but clearly $\Omc\not\models \Omc'$, contradicting the
  assumption that $\Omc$ is finitely characterizable.
\end{proof}

\lemsaturationproperties*
\begin{proof}
  Let $\Omc$ and $\Omc'$ be left-atomic $\EL$ ontologies with
  $\sig{\Omc'}\cap\NC \subseteq \sig{\Omc}$ and $\Omc \not \models \Omc'$. We
  assume without loss of generality that $\Omc'$ contains only concept
  equivalences. As $\Omc \not \models \Omc'$, there must be some
  $A \equiv D \in \Omc'$ such that $\Omc \not \models A \equiv D$. As
  $\sig{\Omc'}\cap\NC \subseteq \sig{\Omc}$, it must be the case that
  $A \in \sig{\Omc}$.

  To obtain the desired concept $C$ with $\rd{C} \leq \rd{\Omc}$,
  $(\Imc_C, a_C) \models^p \Omc$ and $(\Imc_C, a_C) \not \models^p \Omc'$, we
  use the following construction. Let $\Sigma = \sig{\Omc}$. For every concept
  $F$, let
  \begin{align*}
    F_\Omc = \bigsqcap \{ E \mid \rd{E} \leq \rd{\Omc}, \sig{E} \subseteq \Sigma, \Omc \models F \sqsubseteq E \},
  \end{align*}
  where concepts occurring in the conjunction are considered up to equivalence.
  By construction, $\Omc \models F \sqsubseteq F_\Omc$. We show that
  $(\Imc_{F_\Omc},a_{F_\Omc})\models^p\Omc$.

  Let $B\sqsubseteq E\in\Omc$ and assume that $a_{F_\Omc}\in B^{\Imc_{F_\Omc}}$.
  Then $\models F_\Omc\sqsubseteq B$, and consequently
  $\Omc\models F\sqsubseteq B$. Since $\Omc\models B\sqsubseteq E$, we obtain
  $\Omc\models F\sqsubseteq E$. Moreover, $\rd{E}\leq\rd{\Omc}$ and
  $\sig{E}\subseteq\Sigma$, so $E$ occurs, up to equivalence, as a conjunct of
  $F_\Omc$. Hence $a_{F_\Omc}\in E^{\Imc_{F_\Omc}}$. Now let $B\equiv E\in\Omc$.
  Applying the same argument as for concept inclusions in both directions yields
  $a_{F_\Omc}\in B^{\Imc_{F_\Omc}}$ if and only if
  $a_{F_\Omc}\in E^{\Imc_{F_\Omc}}$. Thus
  $(\Imc_{F_\Omc},a_{F_\Omc})\models^p\Omc$.

  We now select the desired concept $C$ based on $A \equiv D$. If
  $\rd{D} > \rd{\Omc}$, then set $C = A_{\Omc}$. Then
  $(\Imc_C, a_C) \models^p \Omc$. Moreover, $\models C \sqsubseteq A$, while
  $\rd{C} \leq \rd{\Omc} < \rd{D}$ implies $\not\models C \sqsubseteq D$. Hence
  $(\Imc_C, a_C) \not \models^p A \equiv D$, and therefore
  $(\Imc_C, a_C) \not \models^p \Omc'$, as required.

  Thus, assume that $\rd{D} \leq \rd{\Omc}$. If
  $\Omc \not \models A \sqsubseteq D$, then set $C = A_\Omc$. Then
  $(\Imc_C, a_C) \models^p \Omc$ and $\models C \sqsubseteq A$. Moreover,
  $\Omc \models A \sqsubseteq C$, and thus $\models C \sqsubseteq D$ would imply
  $\Omc \models A \sqsubseteq D$, a contradiction. Hence
  $(\Imc_C, a_C) \not \models^p A \sqsubseteq D$, and therefore
  $(\Imc_C, a_C) \not \models^p \Omc'$, as required.

  If on the other hand $\Omc \models A \sqsubseteq D$, then
  $\Omc \not \models D \sqsubseteq A$. Moreover, $\sig{D}\subseteq\Sigma$, since
  otherwise interpreting all symbols outside $\Sigma$ as empty in a model of
  $\Omc$ that satisfies $A$ would refute $A\sqsubseteq D$. Set $C=D_\Omc$. Then
  $\rd{C}\leq\rd{\Omc}$ and $(\Imc_C,a_C)\models^p\Omc$. Moreover,
  $\models C \sqsubseteq A$ would imply $\Omc\models D\sqsubseteq A$. As $D$ is
  a conjunct of $C$, it follows that $(\Imc_C,a_C)\not\models^p D\sqsubseteq A$,
  and therefore $(\Imc_C,a_C)\not\models^p\Omc'$.
\end{proof}

\laop*

\begin{proof}
  Let $\Omc$ be a left-atomic $\EL$ ontology with $\rd{\Omc} = n$ and
  $\sig{\Omc} = \Sigma$. Choose a set $\Gamma$ of \EL concepts $C$ with
  $\mn{sig}(C) \subseteq \Sigma$ and $\mn{rd}(C) \leq n$ such that the following
  two conditions are satisfied:
  \begin{enumerate}
    \item if $C_1,C_2 \in \Gamma$ are distinct, then
          $\not\models C_1 \equiv C_2$;
    \item for every \EL concept $C$ with $\mn{sig}(C) \subseteq \Sigma$ and
          $\mn{rd}(C) \leq n$, there is a $C' \in \Gamma$ with
          $\models C \equiv C'$.
  \end{enumerate}
  Then $\Gamma$ is finite because there are only finitely many pairwise
  non-equivalent \EL concepts of bounded role depth and fixed signature. Set
  \begin{align*}
    P &= \{(\Imc_C, a_{C}) \mid C \in \Gamma \text{ and } (\Imc_C, a_{C}) \models^p \Omc\}\ \text{and}\\
    N &= \{(\Imc_{C}, a_{C}) \mid C \in \Gamma \text{ and } (\Imc_C, a_{C}) \not \models^p \Omc\}.
  \end{align*}
  We show that $(P, N)$ is a finite characterization of $\Omc$.

  By construction of $(P, N)$, every $(\Imc_C, a_C) \in P$ satisfies
  $(\Imc_C, a_C) \models^p \Omc$ and every $(\Imc_C, a_C) \in N$ satisfies
  $(\Imc_C, a_C) \not \models^p \Omc$. Hence, $\Omc$ fits $(P, N)$.

  It remains to show that if a left-atomic \EL ontology fits $(P,N)$ then it is
  equivalent to $\Omc$. Let $\Omc'$ be a left-atomic \EL ontology with
  $\sig{\Omc'} \subseteq \Sigma$ such that $\Omc'$ fits $(P, N)$. Without loss
  of generality we assume that $\Omc$ and $\Omc'$ contain only concept
  equivalences. We show that $\Omc \models \Omc'$ and $\Omc' \models \Omc$. We
  begin with $\Omc \models \Omc'$. Assume for contradiction that
  $\Omc \not \models \Omc'$. By Lemma~\ref{lem:saturation-properties}, there is
  an \EL concept $C$ such that $\sig{C} \subseteq \Sigma$, $\rd{C} \leq n$,
  $(\Imc_C, a_C) \models^p \Omc$, and $(\Imc_C, a_C) \not\models^p \Omc'$. Then
  there is a $C'\in \Gamma$ with $\models C \equiv C'$. This implies
  $(\Imc_{C'}, a_{C'}) \models^p \Omc$ and
  $(\Imc_{C'}, a_{C'}) \not\models^p \Omc'$. The former implies
  $(\Imc_{C'}, a_{C'}) \in P$, and since $\Omc'$ fits $(P, N)$, this entails
  $(\Imc_{C'}, a_{C'})\models^p \Omc'$, contradicting the latter.

  Therefore $\Omc \models \Omc'$. We continue to show that $\Omc' \models \Omc$.
  For this, let
  \[
    \Omc'' = \{ A \equiv C \mid A \in \Sigma \cap \NC, C\in \Gamma, \Omc' \models A \equiv C \}.
  \]
  Clearly, $\Omc' \models \Omc''$, $\Sigma \cap \NC \subseteq \sig{\Omc''}$, and
  $\rd{\Omc''} \leq n$. We show that $\Omc''$ fits $N$. Let $e\in N$. Since
  $\Omc'$ fits $N$, there is an equivalence $A \equiv C \in \Omc'$ with
  $e \not\models^p A \equiv C$. Suppose $\rd{C} > n$, and let $A_\Omc =
  \bigsqcap \{D \mid \rd{D} \leq n, \sig{D} \subseteq \Sigma, \text{ and } \Omc
  \models A \sqsubseteq D\}$. Then $\rd{A_\Omc} \leq n$, hence there is an \EL
  concept $D\in \Gamma$ with $\models A_\Omc \equiv D$. This implies by
  construction of $A_\Omc$ that $(\Imc_D, a_D) \models^p \Omc$, and thus
  $(\Imc_D, a_D) \in P$. But $a_D \in A^{\Imc_D}$ and $a_D \not\in C^{\Imc_D}$
  because $\rd{D} \leq n < \rd{C}$, contradicting that $\Omc'$ fits $P$. Hence
  $\rd{C} \leq n$. Choose $C'\in \Gamma$ with $\models C \equiv C'$. Since
  $A \in \sig{\Omc'} \subseteq \Sigma$ and trivially $\Omc' \models A \equiv C$,
  we have $A \equiv C' \in \Omc''$, and therefore $e \not\models^p \Omc''$. Thus
  $\Omc''$ fits $N$.

  Assume for contradiction that $\Omc'' \not \models \Omc$. Then, by
  Lemma~\ref{lem:saturation-properties}, there exists a $C$ such that
  $\sig{C} \subseteq \sig{\Omc''}$, $\rd{C} \leq \rd{\Omc''}$,
  $(\Imc_C, a_C) \models^p \Omc''$ and $(\Imc_C, a_C) \not \models^p \Omc$.
  Since $\rd{\Omc''} \leq \rd{\Omc} = n$, there is a $C'\in \Gamma$ with
  $\models C \equiv C'$. Thus, by construction, $(\Imc_{C'}, a_{C'}) \in N$. As
  $\Omc''$ fits $N$, this entails $(\Imc_{C'}, a_{C'}) \not\models^p \Omc''$.
  Since $\models C \equiv C'$, this implies
  $(\Imc_{C}, a_{C}) \not\models^p \Omc''$, a contradiction.

  Hence, $\Omc'' \models \Omc$ and thus $\Omc' \models \Omc$, as required.

  \medskip

  It remains to estimate the size of the construction. Let $\Sigma = \sig{\Omc}$
  and $n = \rd{\Omc}$. For $m \geq 0$ let $K_m(\Sigma)$ be the number of
  non-equivalent $\EL$ concepts over $\Sigma$ of role depth at most $m$. If
  $p=|\Sigma\cap\NC|$ and $q=|\Sigma\cap\NR|$, then
  $$
    K_0(\Sigma)=2^p \qquad\text{and}\qquad
    K_{i+1}(\Sigma)\leq 2^{p+q K_i(\Sigma)}.
  $$
  It follows by induction that $K_i(\Sigma)$ is at most $(i+1)$-fold exponential
  in $|\Sigma|$. There is a representative of each equivalence class of
  equivalent concepts that contains at most one conjunct for each concept name
  and at most one conjunct $\exists r.D$ for each role name $r$ and each
  equivalence class of concepts of depth at most $i-1$. Thus the sizes of the
  representatives, and hence of their canonical pointed tree models, satisfy the
  same bound. Since the construction uses at most $K_n(\Sigma)$ examples, its
  total size is at most $(n+1)$-fold exponential in $|\Sigma|$. Hence, the size
  of the construction grows non-elementarily in the role depth of the ontology.
\end{proof}

In the proof of Theorem~\ref{thm:left-atomic-lower-bound}, we use the following
estimate.
\begin{lemma}
  \label{lem:combinatorial-lower-bound}
  For all $m\geq 6$,
  $$
    \binom{m}{\lfloor \frac{m}{2}\rfloor}\geq 2^{\lfloor \frac{m}{2}\rfloor+1}.
  $$
\end{lemma}
\begin{proof}
  Let $k=\lfloor \frac{m}{2}\rfloor$. Then $k\geq 3$ and $m-k\geq k$, and thus
  $$
    \binom{m}{k} %
    = \frac{m!}{k!\,(m-k)!} %
    = \prod_{j=1}^{k}\frac{m-k+j}{j} %
    \geq \prod_{j=1}^{k}\frac{k+j}{j}.
  $$
  Every factor $\frac{k+j}{j}$ is at least $2$, and the factor for $j=1$ is
  $k+1\geq 4$. Hence $\binom{m}{k}\geq 4\cdot 2^{k-1}=2^{k+1}$.
\end{proof}

\theoremleftatomiclowerbound*

\begin{proof}
  To construct the desired ontologies $\Omc_n$, we use concept names
  $A_1,A_2,A_3,A_4,B_1,B_2$ and role names $r,s$. For $i\geq 1$ we recursively
  define concepts $C_i$ and sets of concepts $X_i$ by
  \begin{align*}
    C_1     &\coloneq A_1 \sqcap A_2 \sqcap A_3 \sqcap A_4\\
    C_{i+1} &\coloneq\exists s.C_i\\
    X_1     &\coloneq
              \Big\{ A_j \sqcap A_\ell \mid 1 \leq j < \ell \leq 4  \Big\}\\
    X_{i+1} &\coloneq \Big\{ \bigsqcap_{D\in S}\exists s.D \mid
              S\subseteq X_i,\ |S|=\Big\lfloor \frac{|X_i|}{2}\Big\rfloor
              \Big\}.
  \end{align*}

  For every $i\geq 1$, the following properties hold:
  \begin{enumerate}
    \item $X_i$ is an antichain under $\sqsubseteq$,
    \item $\models C_i \sqsubseteq D$ and $\not\models D\sqsubseteq C_i$ for
          $D\in X_i$.
  \end{enumerate}

  We show this by induction on $i$. For $i=1$, the claim follows from the
  definition of $X_1$ and $C_1$: the concepts in $X_1$ are pairwise incomparable
  under $\sqsubseteq$, and every $D\in X_1$ satisfies $\models C_1\sqsubseteq D$
  and $\not\models D\sqsubseteq C_1$. For the induction step, let
  $S,T \subseteq X_i$ with $|S|=|T|=\big\lfloor\frac{|X_i|}{2}\big\rfloor$. Then
  $D_S\coloneq\bigsqcap\{\exists s.E \mid E\in S\}$ and
  $D_T\coloneq\bigsqcap\{\exists s.E \mid E\in T\}$ are elements of $X_{i+1}$.
  By standard semantical arguments $\models D_S\sqsubseteq D_T$ if and only if
  for every $E\in T$ there is some $F\in S$ with $\models F\sqsubseteq E$. Since
  by induction hypothesis $X_i$ is an antichain under $\sqsubseteq$, for
  $E,F\in X_i$ we have $\models F\sqsubseteq E$ if and only if $F=E$. Hence,
  $\models D_S \sqsubseteq D_T$ is equivalent to $T\subseteq S$. As $S$ and $T$
  have the same cardinality, this is equivalent to $S=T$. Thus $X_{i+1}$ is an
  antichain.

  Furthermore, for every $D\in X_{i+1}$, there is some $S \subseteq X_i$ such
  that $D = \bigsqcap \{\exists s. E \mid E\in S\}$. Since by the induction
  hypothesis $\models C_i\sqsubseteq F$ for every $F\in X_i$ and
  $C_{i+1} = \exists s.C_i$, we have $\models C_{i+1} \sqsubseteq D$.
  Conversely, if $\models D\sqsubseteq C_{i+1}$, then by the same standard
  semantical argument some $E\in S$ satisfies $\models E\sqsubseteq C_i$,
  contradicting the induction hypothesis.

  \medskip

  Next, we show that $|X_n|\geq 2\uparrow\uparrow(n+1)$ for all $n\geq 1$. By
  construction
  $$
    |X_1| = 6 \qquad\text{and}\qquad %
    |X_{i+1}| = \binom{|X_i|}{\big\lfloor \frac{|X_i|}{2}\big\rfloor}
    \quad \text{ for } i\geq 1.
  $$
  Hence $|X_1| \geq 2\uparrow\uparrow 2$ and
  $|X_2| = \binom{6}{3} = 20 \geq 2\uparrow\uparrow 3$. For $n\geq 3$, we show
  by induction on $i\geq 3$ the stronger claim
  $|X_i|\geq 2\cdot(2\uparrow\uparrow(i+1))$. For $i=3$, we have
  $|X_3| = \binom{20}{10} = 184756 \geq 131072 = 2\cdot(2\uparrow\uparrow 4)$.
  For the induction step, let $m=|X_i|$. By the induction hypothesis,
  $m\geq 2\cdot(2\uparrow\uparrow(i+1))$, and thus
  $\lfloor \frac{m}{2}\rfloor\geq 2\uparrow\uparrow(i+1)$. Since $m\geq 6$,
  Lemma~\ref{lem:combinatorial-lower-bound} yields
  \begin{align*}
    |X_{i+1}| &= \binom{m}{\lfloor \frac{m}{2}\rfloor}
                \geq 2^{\lfloor \frac{m}{2}\rfloor+1}
                \geq 2^{(2\uparrow\uparrow(i+1))+1}\\
              &= 2\cdot 2^{2\uparrow\uparrow(i+1)}
                = 2\cdot(2\uparrow\uparrow(i+2)),
  \end{align*}
  completing the induction.

  We now show that for every $n \geq 1$, there exists an ontology $\Omc_n$ with
  the claimed properties. Define
  $$
    \Omc_n \coloneq \{ %
    B_1\equiv \exists r.\top,\quad %
    B_2\equiv \exists r.C_n,\quad %
    B_1\sqsubseteq B_2 \}.
  $$
  This ontology is acyclic, left-atomic, has role depth $n$, and has size
  $O(n)$.

  For every $E\in X_n$, define the acyclic left-atomic ontology
  \begin{align*}
    \Omc_E &\coloneq \{ %
             B_1\equiv \exists r.\top,\quad %
             B_2\equiv \exists r. E,\quad %
             B_2\sqsubseteq \exists r.C_n %
             \}\cup {}\\
           &\phantom{{}\coloneq{}}
             \{B_1\sqsubseteq \exists r. F \mid F\in X_n,\ F\neq E\}.
  \end{align*}
  All ontologies $\Omc_E$ are acyclic because they only contain $B_1$, $B_2$ on
  the left-hand side of concept inclusions and equivalences, and neither $B_1$
  nor $B_2$ occurs in the right-hand side of any concept inclusion or
  equivalence.

  We show that for every $E\in X_n$, every pointed interpretation $(\Imc,a)$
  with $(\Imc,a)\models^p\Omc_n$ also satisfies $(\Imc,a)\models^p\Omc_E$. Let
  $(\Imc,a)\models^p\Omc_n$. If $a\not\in B_1^\Imc$, then
  $a\not\in(\exists r.\top)^\Imc$, so $a$ has no $r$-successor. Hence none of
  $\exists r.C_n$ and $\exists r.F$ with $F\in X_n$ hold at $a$. Since
  $B_2 \equiv \exists r. C_n\in \Omc_n$ this implies $a\not\in B_2^\Imc$. Thus
  $(\Imc,a)\models^p\Omc_E$.

  If $a\in B_1^\Imc$, then $a\in (\exists r. \top)^\Imc$ and $a\in B_2^\Imc$,
  and thus $a\in(\exists r.C_n)^\Imc$. Since $\models C_n\sqsubseteq F$ for all
  $F\in X_n$ by Property~2 above, we get $a\in (\exists r.F)^\Imc$ for all
  $F\in X_n$, and hence specifically $a\in (\exists r. E)^\Imc$. Thus again
  $(\Imc,a)\models^p\Omc_E$.

  \smallskip

  Next we show that $\Omc_E$ is not equivalent to $\Omc_n$. Construct an
  interpretation $\Jmc_E$ as follows.
  \begin{align*}
    \Delta^{\Jmc_E} &= \biguplus_{\mathclap{F\in X_n\setminus\{E\}}} \Delta^{\Imc_F} \uplus \{a\} \quad
                      B_1^{\Jmc_E} = \{a\} \quad B_2^{\Jmc_E} = \emptyset\\
    A_i^{\Jmc_E}    &= \biguplus_{\mathclap{F\in X_n\setminus\{E\}}} A_i^{\Imc_F} \text{ for } 1 \leq i \leq 4 \quad
                      s^{\Jmc_E} = \biguplus_{\mathclap{F\in X_n\setminus\{E\}}} s^{\Imc_F}\\
    r^{\Jmc_E}      &= \{(a,a_F) \mid F\in X_n\setminus\{E\}\}
  \end{align*}
  We show that $\Jmc_E \models \Omc_E$ but $\Jmc_E \not\models \Omc_n$. It is
  easy to verify from the construction that for every
  $c\in\Delta^{\Jmc_E}\setminus \{a\}$, we have $c\not\in B_1^{\Jmc_E}$,
  $c\not\in B_2^{\Jmc_E}$, and $(c,d)\not\in r^{\Jmc_E}$ for all
  $d\in \Delta^{\Jmc_E}$, and thus trivially $(\Jmc_E,c) \models^p \Omc_E$ and
  $(\Jmc_E,c) \models^p \Omc_n$. Therefore it remains to show that
  $(\Jmc_E,a) \models^p \Omc_E$ and $(\Jmc_E,a) \not\models^p \Omc_n$. The
  latter holds because $a\in B_1^{\Jmc_E}$ and $a\not\in B_2^{\Jmc_E}$.

  For the former we have to show that $a \in (\exists r.\top)^{\Jmc_E}$,
  $a \notin (\exists r.E)^{\Jmc_E}$, and, for all $F\in X_n$ with $F\neq E$,
  $a \in (\exists r.F)^{\Jmc_E}$. First, $a \in (\exists r.\top)^{\Jmc_E}$ holds
  because $X_n\setminus\{E\}$ is non-empty and thus $a$ has an $r$-successor.
  Moreover, for every $F\in X_n$, the truth of $F$ at an $r$-successor $a_G$ of
  $a$ in $\Jmc_E$ is the same as in the canonical tree model $(\Imc_G,a_G)$.
  Hence $a_G\in F^{\Jmc_E}$ if and only if $\models G\sqsubseteq F$. Since $X_n$
  is an antichain, this is the case if and only if $F=G$. Therefore
  $a \in (\exists r.F)^{\Jmc_E}$ if and only if $F\neq E$. It follows that
  $(\Jmc_E,a)\models^p\Omc_E$, and therefore $\Jmc_E\models\Omc_E$. Since
  $(\Jmc_E,a)\not\models^p\Omc_n$, we have $\Jmc_E\not\models\Omc_n$, and hence
  $\Omc_E\not\equiv\Omc_n$.

  \medskip

  Now let $(P,N)$ be a finite characterization of $\Omc_n$ w.r.t.\ acyclic
  left-atomic $\EL$ ontologies. For every $E\in X_n$, $\Omc_E$ fits all positive
  examples in $P$, but no $\Omc_E$ is equivalent to $\Omc_n$. Hence there must
  be some negative example $e\in N$ such that $e\models^p\Omc_E$.

  We show that one negative example can satisfy at most one ontology $\Omc_E$
  with $E\in X_n$. Let $e=(\Imc,a)\in N$ and suppose $e\models^p\Omc_E$ for some
  $E\in X_n$. Since $e\in N$ and $\Omc_n$ fits $N$, we have
  $e\not\models^p\Omc_n$. As $e\models^p\Omc_E$,
  $e\models^p B_1\equiv \exists r.\top$ and
  $e\models^p B_2\sqsubseteq \exists r.C_n$, and thus $e\not\models^p\Omc_n$
  implies $e \not\models^p B_1 \sqsubseteq B_2$ or
  $e \not\models^p \exists r. C_n \sqsubseteq B_2$. In both cases
  $a\not\in B_2^\Imc$. If $a\not\in B_1^\Imc$, then
  $a\not\in(\exists r. \top)^\Imc$, and thus also
  $a \not\in(\exists r. C_n)^\Imc$. Together with $a\not\in B_2^\Imc$ this
  yields $e \models^p \Omc_n$, a contradiction. Hence $a\in B_1^\Imc$. Since
  $e\models^p B_2\equiv \exists r.E$, we get $a\not\in (\exists r.E)^\Imc$. And
  since $e\models^p B_1\sqsubseteq \exists r.F$ for every $F\in X_n$ with
  $F\neq E$, we get $a\in (\exists r.F)^\Imc$ for all $F\in X_n$ with $F\neq E$.
  Thus $E$ is uniquely determined by $e$, namely as the unique element of $X_n$
  such that $a\not\in (\exists r.E)^\Imc$. Consequently, a single negative
  example can separate $\Omc_n$ from at most one ontology $\Omc_E$ with
  $E\in X_n$. Therefore
  $$
    |N|\geq |X_n|\geq 2\uparrow\uparrow (n+1),
  $$
  as required.
\end{proof}

\propositionELIleftatomicfails*

\begin{proof}
  Let $(P, N)$ be a finite collection of (finite) pointed examples such that
  $\Omc$ fits $(P, N)$. For $n \geq 0$, consider the concept
  \[
    C_n = \exists s. (\exists r.\exists r^-)^n. \exists r.A.
  \]
  Observe that $\models C_m \sqsubseteq C_n$ for $m \leq n$. Hence, for each
  $(\Imc, a) \in N$, it is either the case that $a \in C_n^\Imc$ for no
  $n \geq 0$, or it is the case that there is a least $m \geq 0$ such that
  $a \in C_n^\Imc$ for all $n \geq m$. Let $\hat m$ be the maximum of all such
  least $m$, if any, and let $\hat m = 0$ otherwise. Consider the ontology
  \begin{align*}
    \Omc' = \{{}           & B_1 \sqsubseteq C_{\hat m + 1}, B_1 \equiv \exists s. \exists r. \top,\\
    \phantom{\Omc' = \{{}} & B_2 \sqsubseteq \exists s. \exists r.A, B_2 \equiv C_{\hat m}\}.
  \end{align*}
  We claim that $\Omc'$ also fits $(P, N)$. Let $(\Imc, a) \in P$. We show that
  $(\Imc, a) \models^p \Omc'$. If $a \in B_1^\Imc$, then
  $a \in (\exists s.\exists r.A)^\Imc$, as $(\Imc, a) \models^p \Omc$, hence
  $a \in C_{ \hat m + 1}^\Imc$ and $a \in (\exists s. \exists r.\top)^\Imc$. If
  $a \in (\exists s. \exists r.\top)^\Imc$, then $a \in B_1^\Imc$, as
  $(\Imc, a) \models^p \Omc$. Hence $(\Imc, a)$ satisfies the first two members
  of $\Omc'$. If $a \in B_2^\Imc$, then $a \in (\exists s.\exists r.A)^\Imc$, as
  $(\Imc, a) \models^p \Omc$. Thus also $a \in C_{\hat m}^\Imc$. If
  $a \in C_{\hat m}^\Imc$, then also $a \in (\exists s. \exists r.\top)^\Imc$.
  As $(\Imc, a) \models^p \Omc$, it also follows that $a \in B_2^\Imc$.
  Therefore $(\Imc, a) \models^p \Omc'$.

  Let $(\Imc, a) \in N$. We show that $(\Imc, a) \not \models^p \Omc'$. Assume
  for contradiction that $(\Imc, a) \models^p \Omc'$. We argue that then
  $(\Imc, a) \models^p \Omc$. If $a \in B_1^\Imc$, then
  $a \in C_{\hat m + 1}^\Imc$ and by choice of $\hat m$, also
  $a \in C_{\hat m}^\Imc$. Thus, $a \in B_2^\Imc$, and hence
  $a \in (\exists s.\exists r.A)^\Imc$. Therefore,
  $(\Imc, a) \models^p B_1 \sqsubseteq \exists s.\exists r.A$. If
  $a \in B_2^\Imc$, then $a \in (\exists s. \exists r.A)^\Imc$ and thus
  $a \in (\exists s. \exists r.\top)^\Imc$. If on the other hand
  $a \in (\exists s. \exists r.\top)^\Imc$, then $a \in B_1^\Imc$, and hence
  $a \in C_{\hat m + 1}^\Imc$. By choice of $\hat m$ therefore
  $a \in C_{\hat m}^\Imc$ and hence $a \in B_2^\Imc$. Therefore,
  $(\Imc, a) \models^p B_2 \equiv \exists s. \exists r. \top$. For the remaining
  two members of $\Omc$ it can be verified directly that they hold. Thus,
  $(\Imc, a) \models^p \Omc$. This contradicts the fact that $\Omc$ fits
  $(P, N)$ and $(\Imc, a) \in N$. Therefore $(\Imc, a) \not \models^p \Omc'$.

  It remains to show that $\Omc'$ and $\Omc$ are not equivalent. For this
  consider the canonical interpretation of $C = B_1 \sqcap C_{\hat m + 1}$. It
  is easy to see that $\Imc_C \models \Omc'$ as
  $B_2^{\Imc_C} = C_{\hat m}^{\Imc_C} = \emptyset$ and that
  $\Imc_C \not \models \Omc$ as
  $B_2^{\Imc_C} \neq (\exists s.\exists r.\top)^{\Imc_C}$.

  This means that $(P, N)$ cannot be a finite characterization of $\Omc$.
\end{proof}

\theoremELIleftatomiconlyinclusions*

\begin{proof}
  To construct the finite characterization given a primitive $\ELI$ ontology, we
  extend the construction of $\ELI$ concept split partners
  by~\citet{kr/FortinKRSWZ22}. This construction is based on a type elimination
  procedure.

  For a finite set $S$ of $\ELI$ concepts, let $S'$ be the closure of $S$ under
  taking subconcepts. That is, $S'$ is the smallest set that contains all
  concepts in $S$ and satisfies the condition that for all $C \in S'$,
  $\subconcepts{C} \subseteq S'$. An $S'$-type $t$ is then a set
  $t \subseteq S'$ such that
  \begin{itemize}
    \item if $\top \in S'$, then $\top \in t$,
    \item for all $C \sqcap D \in S'$, $C, D \in t$ if and only if
          $C \sqcap D \in t$.
  \end{itemize}
  Let $r$ be a role name. A pair of $S'$-types $(t_1, t_2)$ is $r$-coherent if
  for all $\exists r.C \in S'$, $C \in t_2$ implies $\exists r.C \in t_1$ and
  for all $\exists r^-.C \in S'$, $C \in t_1$ implies $\exists r^-.C \in t_2$.

  Let $T$ denote the set of all $S'$-types. We apply a standard type elimination
  procedure to $T$: Repeatedly remove from $T$ all types $t$ such that there is
  some $\exists r.C \in t$ but no $t' \in T$ such that $(t,t')$ is $r$-coherent
  and $C \in t'$. Similarly, remove from $T$ all types $t'$ such that there is a
  $\exists r^-.C \in t'$ but no $t \in T$ such that $(t,t')$ is $r$-coherent and
  $C \in t$. Let $T'$ denote the result.

  From $T'$ we construct the interpretation $\Imc$ given by
  \begin{align*}
    \Delta^\Imc &= T'\\
    A^\Imc      &= \{ t \in T' \mid A \in t \}\\
    r^\Imc      &= \{ (t, t') \in T' \times T' \mid (t, t') \text{ is $r$-coherent } \} \\
    s^\Imc      &= \emptyset
  \end{align*}
  for $A \in \NC$, $r \in \sig{S} \cap \NR$ and $s \in \NR \setminus \sig{S}$.

  We show that $\Imc$ has the following two properties:
  \begin{enumerate}
    \item for all $C \in S'$ and $t \in T'$, $t \in C^\Imc$ if and only if
          $C \in t$.
    \item for any interpretation $\Jmc$ that only interprets concept names and
          role names that occur in $S$ and for all $a \in \Delta^\Jmc$,
          $(\Jmc, a) \preceq_{\ELI} (\Imc, t)$ where
          $t = \{C \in S' \mid a \in C^\Jmc\}$.
  \end{enumerate}

  We show the first point by induction on the structure of $C$. If $C=\top$,
  then the claim is immediate since $\top^\Imc=\Delta^\Imc$ and $\top\in t$ for
  every $t\in T'$. If $C$ is a concept name, then $t \in C^\Imc$ if and only if
  $C \in t$ holds by construction of $\Imc$. If $C$ is a conjunction
  $D_1 \sqcap D_2$, then by definition of $S'$-types, $D_1 \sqcap D_2 \in t$ if
  and only if $D_1 \in t$ and $D_2 \in t$. The property then follows from the
  induction hypothesis. If $C$ is an existential restriction $\exists r.D$,
  first assume that $t \in C^\Imc$. Then there is a $t' \in T'$ such that
  $(t, t') \in r^\Imc$ and $t' \in D^\Imc$. By construction of $\Imc$, $(t, t')$
  is $r$-coherent and by the induction hypothesis $D \in t'$. The definition of
  $r$-coherent then implies $\exists r.D \in t$, as required. Second, assume
  that $C \in t$. As no iteration of the type elimination removed $t$ from $T'$,
  there must be a $t' \in T'$ such that $(t, t')$ is $r$-coherent and
  $D \in t'$. Thus, by the induction hypothesis $t' \in D^{\Imc}$ and by the
  construction of $\Imc$, $(t, t') \in r^\Imc$. Hence $t \in C^\Imc$. The same
  argument applies if $C$ is an existential restriction $\exists r^-.D$.

  To show the second point, we show that
  \[
    Z = \{(a, t) \mid a \in \Delta^\Jmc, t = \{C \in S' \mid a \in C^\Jmc\} \}
  \]
  is an $\ELI$ simulation from $\Jmc$ to $\Imc$. We first show that
  $M \subseteq T'$ for
  $M = \{ t \mid a \in \Delta^\Jmc, t = \{C \in S' \mid a \in C^\Jmc\}\}$.
  Clearly, $M \subseteq T$. We show that every type elimination step maintains
  this property. Let $\hat T'$ be the result of applying one step of type
  elimination to a set $\hat T$ of $S'$-types with $M \subseteq \hat T$. If
  $M \not\subseteq \hat T'$, then there is a $t \in M$ that was eliminated by
  some step of type elimination, meaning that there is some $\exists r.C \in t$
  but no $t' \in \hat T$ such that $(t, t')$ is $r$-coherent and $C \in t'$ or
  that there is some $\exists r^-.C \in t$ but no $t' \in \hat T$ such that
  $(t', t)$ is $r$-coherent and $C \in t'$. We consider the first case. The
  second case is symmetric. As $\exists r.C \in t$, it must be the case that for
  any corresponding $a \in \Delta^\Jmc$, $a \in (\exists r.C)^\Jmc$. Hence,
  there is a $b \in \Delta^\Jmc$ with $b \in C^\Jmc$ and $(a, b) \in r^\Jmc$.
  Consider $t' = \{ D \in S' \mid b \in D^\Jmc\}$. Clearly, $C \in t'$. We show
  that $(t, t')$ is $r$-coherent. For every $D \in t'$, it follows that
  $b \in D^\Jmc$. Then clearly $a \in (\exists r.D)^\Jmc$ and thus, if
  $\exists r. D\in S'$, then also $\exists r.D \in t$, as desired. Similarly,
  for all $D \in t$, it follows that $a \in D^\Jmc$. Then clearly
  $b \in (\exists r^-.D)^\Jmc$ and thus, if $\exists r^-.D\in S'$, then also
  $\exists r^-.D \in t'$, as desired. Therefore, $t \notin \hat T'$ contradicts
  $t, t' \in \hat T$. Hence, $M \subseteq T'$.

  It remains to show that $Z$ satisfies the conditions of $\ELI$ simulations.
  The first property follows from the definition of $Z$ and the construction of
  $\Imc$. For the second condition, first let $(a, t) \in Z$ and
  $(a, b) \in r^\Jmc$ for some role name $r$. Consider
  $t' = \{ D \in S' \mid b \in D^\Jmc\}$. By the definition of $Z$,
  $(b, t') \in Z$. Then, by the same arguments as above, $(t, t')$ is
  $r$-coherent and thus $(t, t') \in r^\Imc$. The same argument applies to
  $(b, a) \in r^\Jmc$.

  \medskip

  With this construction of the interpretation $\Imc$ in hand, we continue with
  the promised finite characterization. Let $\Omc$ be a primitive $\ELI$
  ontology. Assume without loss of generality that for every concept name $A$
  that occurs, $\Omc$ contains a concept inclusion with $A$ on the left side.
  This is possible since adding the tautology $A \sqsubseteq \top$ preserves
  $\models^p$ for every pointed interpretation. Let
  $A_1 \sqsubseteq C_1, \ldots, A_n \sqsubseteq C_n$ be the concept inclusions
  in $\Omc$. Set $S = \{A_1, C_1, \ldots, A_n, C_n\}$ and compute the
  interpretation $\Imc$ as described above for this $S$.

  Then, set
  \begin{align*}
    P &= \{ (\Imc^p_{A, \Omc}, a_{A,\Omc}) \mid A \sqsubseteq C \in \Omc \} \\
    N &= \{ (\Imc, t) \mid (\Imc, t) \not\models^p \Omc \}.
  \end{align*}

  We show that $(P, N)$ is a finite characterization of $\Omc$. First, we show
  that $\Omc$ fits $(P, N)$. As $(\Imc^p_{A, \Omc}, a_{A, \Omc})$ is the
  point-universal model of $A$ and $\Omc$,
  $(\Imc^p_{A, \Omc}, a_{A, \Omc}) \models^p \Omc$. The pointed interpretations
  $(\Imc, t) \in N$ satisfy $(\Imc, t) \not\models^p \Omc$ by definition of $N$.

  Let $\Omc'$ be a primitive $\ELI$ ontology such that
  $\sig{\Omc'} \subseteq \sig{\Omc}$ and $\Omc'$ fits $(P, N)$. We first show
  that $\Omc \models \Omc'$. Let $A \sqsubseteq C \in \Omc'$. As $\Omc'$ fits
  $P$, it follows that $(\Imc^p_{A,\Omc},a_{A,\Omc})\models^p A\sqsubseteq C$,
  and hence $a_{A,\Omc}\in C^{\Imc^p_{A,\Omc}}$. By the point-universal property
  in Lemma~\ref{lem: point-universal models}, $\Omc\models^p A\sqsubseteq C$. To
  see that $\Omc\models A\sqsubseteq C$, let $\Jmc\models\Omc$ and
  $b\in\Delta^\Jmc$. Then $(\Jmc,b)\models^p\Omc$, and thus
  $(\Jmc,b)\models^p A\sqsubseteq C$. Hence $\Jmc\models A\sqsubseteq C$. Then
  $\Omc \models A \sqsubseteq C$ and therefore $\Omc \models \Omc'$.

  Next, we show that $\Omc' \models \Omc$. Assume for contradiction that
  $\Omc' \not \models \Omc$. Then there is some $A \sqsubseteq C \in \Omc$ such
  that $\Omc' \not \models A \sqsubseteq C$. Then, in turn, there is a model
  $\Jmc$ of $\Omc'$ and $b \in \Delta^\Jmc$ such that $b \in A^\Jmc$ and
  $b \notin C^\Jmc$. We may assume that $\Jmc$ interprets all concept and role
  names that do not occur in $\sig{\Omc}$ as empty. Let
  $t = \{ D \in S' \mid b \in D^\Jmc\}$. Clearly $A \in t$ and $C \notin t$. By
  Property~2 of $\Imc$, $(\Jmc, b) \preceq_\ELI (\Imc, t)$. By Property~1 of
  $\Imc$, $(\Imc, t) \not \models^p A \sqsubseteq C$, and thus
  $(\Imc, t) \in N$. We show that $(\Imc, t) \models^p \Omc'$. Let
  $B \sqsubseteq D \in \Omc'$. If $t \in B^\Imc$, then by definition of $t$,
  $b \in B^\Jmc$. Since $\Jmc$ is a model of $\Omc'$,
  $\Jmc \models B \sqsubseteq D$, and hence, $b \in D^\Jmc$. As
  $(\Jmc, b) \preceq_\ELI (\Imc, t)$, $t \in D^\Imc$. Therefore,
  $(\Imc, t) \models^p \Omc'$ which contradicts that $\Omc'$ fits $(P, N)$.

  \medskip

  It remains to show that the finite characterization can be computed in
  single-exponential time. The size of $S'$ is linear in the size of $\Omc$, and
  there are at most $2^{|S'|}$ different $S'$-types. Thus, the type elimination
  procedure and the construction of $\Imc$ can be carried out in
  single-exponential time. The collection $N$ contains at most one pointed
  example for each remaining type, while $P$ contains only linearly many
  examples. The point-universal models in $P$ can likewise be constructed in
  single-exponential time and have polynomial size. Hence $(P,N)$ can be
  computed in single-exponential time.
\end{proof}

\theoremLAinclusiononlylowerbound*

\begin{proof}
  Fix $k\geq 1$ and let $\Sigma_k = \{ A_0,\ldots,A_k \}$. Set
  $$
    \Omc_k \coloneq
    \{A_0\sqsubseteq A_i,\ A_i\sqsubseteq A_0 \mid 1\leq i\leq k\}.
  $$
  Clearly, $\Omc_k$ is primitive and has size $O(k)$.

  Let $(P,N)$ be a finite characterization of $\Omc_k$. For a pointed
  interpretation $e=(\Imc,a)$, write
  $$
    T_e\coloneq \{i\in\{0,\ldots,k\}\mid a\in A_i^\Imc\}.
  $$
  If $e\models^p\Omc_k$, then either $T_e=\emptyset$ or $T_e=\{0,\ldots,k\}$.

  Now let $\{0\} \subseteq S\subsetneq\{0,\ldots,k\}$. Define
  $$
    \Omc_S \coloneq \{A_i\sqsubseteq A_j \mid i,j\in S\} \cup
    \{A_i\sqsubseteq A_j \mid i,j\notin S\}.
  $$
  Then $\Omc_S$ fits $P$: for every $e=(\Imc,a)\in P$, either $a\in A_i^\Imc$
  for every $i\in\{0,\ldots, k\}$, or $a \notin A_i^\Imc$ for every
  $i\in\{0,\ldots,k\}$, and therefore $e \models^p \Omc_S$.

  Moreover, $\Omc_S$ is not equivalent to $\Omc_k$. Take an interpretation with
  a domain of size one whose single point satisfies exactly the concept names
  $A_i$ with $i\in S$. This interpretation satisfies $\Omc_S$, but it does not
  satisfy $\Omc_k$, since $0\in S$ and $S\subsetneq\{0,\ldots,k\}$.

  Since $(P,N)$ characterizes $\Omc_k$, $\Omc_S$ must fail to fit $(P,N)$. As
  $\Omc_S$ fits $P$, there must be some $e = (\Imc,a)\in N$ such that
  $e\models^p \Omc_S$. Let $\{0\} \subseteq S' \subsetneq \{0,\ldots, k\}$ with
  $S'\neq S$. We show that $e\not\models^p \Omc_{S'}$, which implies that there
  are at least $2^k-1$ negative examples. Since $\Omc_k$ fits $(P,N)$, we have
  $e\not\models^p \Omc_k$, and hence $T_e$ is neither empty nor
  $\{0,\ldots,k\}$.

  Since $e\models^p \Omc_S$, for all $i,j\in S$ we have $a\in A_i^\Imc$ iff
  $a\in A_j^\Imc$, and for all $i,j\notin S$ we have $a\in A_i^\Imc$ iff
  $a\in A_j^\Imc$. As $T_e$ is neither empty nor $\{0,\ldots,k\}$ and $0\in S$,
  it follows that if $0\in T_e$, then $S=T_e$, and otherwise
  $S=\{0,\ldots,k\}\setminus T_e$.

  Assume for contradiction that $e\models^p \Omc_{S'}$. By the same argument, if
  $0\in T_e$, then $S'=T_e$, and otherwise $S'=\{0,\ldots,k\}\setminus T_e$.
  Hence $S'=S$, contradicting the choice of $S'$. Therefore
  $e\not\models^p \Omc_{S'}$.

  There are exactly $2^k-1$ sets $S$ with
  $\{0\}\subseteq S\subsetneq\{0,\ldots,k\}$. Hence $|N|\geq 2^k-1$, as
  required.
\end{proof}

\theoremELacyclicleftatomiconlyinclusions*

Let $(\Imc, a)$ be a pointed interpretation and $L \subseteq \NC$. Define
$(\Imc_L, a)$ with $\Delta^{\Imc_L} = \Delta^{\Imc}$, $r^{\Imc_L} = r^{\Imc}$
for all $r\in \NR$, and for every $A\in\NC$,
$$
  A^{\Imc_L} =
  \begin{cases}
    A^{\Imc} \cup \{a\} & \text{if } A\in L,\\
    A^{\Imc} \setminus \{a\} & \text{if } A\not\in L.
  \end{cases}
$$

\smallskip

We now continue with the proof of
Theorem~\ref{thm:EL-acyclic-left-atomic-only-CIs}.

\begin{proof}
  Let $\Omc$ be an acyclic primitive $\EL$ ontology with $\sig{\Omc} = \Sigma$.
  Replacing an inclusion $A \sqsubseteq C_1 \sqcap C_2$ by the two inclusions
  $A \sqsubseteq C_1$ and $A \sqsubseteq C_2$ does not change $\models^p$ for
  any pointed interpretation. We may thus assume without loss of generality that
  every $A\sqsubseteq C \in \Omc$ is such that $C = \top$, $C$ is a concept name
  different from $A$, or $C$ is of the form $\exists r.D$.

  For $A\sqsubseteq C\in\Omc$, set
  \begin{align*}
    L_{A \sqsubseteq C} &\coloneq \{A\} \cup{}\\
                        &\phantom{{}\coloneq{}} \{B\in\Sigma\cap\NC \mid
                          \Omc\models A\sqsubseteq B,\
                          \Omc\not\models B\sqsubseteq C \}.
  \end{align*}

  Define
  \begin{align*}
    P &= \big\{(\Imc^p_{A,\Omc},a_{A,\Omc})\mid A\in\Sigma\cap\NC\big\},\\
    N &= \big\{(\Imc_{L_{A \sqsubseteq C}},a) \mid
        A\sqsubseteq C\in\Omc,\ \dual{\Sigma}{C}=\{(\Imc,a)\} \big\}.
  \end{align*}

  We first show that $\Omc$ fits $(P,N)$. By the construction of point-universal
  models, $(\Imc^p_{A, \Omc}, a_{A, \Omc}) \models^p \Omc$ for every
  $A\in \Sigma \cap \NC$. Hence $\Omc$ fits $P$. Now let
  $(\Imc_{L_{A \sqsubseteq C}},a)\in N$ with $A\sqsubseteq C\in\Omc$ and
  $\dual{\Sigma}{C}=\{(\Imc,a)\}$. As $\dual{\Sigma}{\top} = \emptyset$, we have
  $C \neq \top$. Since $A\in L_{A \sqsubseteq C}$, we have
  $a\in A^{\Imc_{L_{A \sqsubseteq C}}}$. It remains to show
  $a\not\in C^{\Imc_{L_{A \sqsubseteq C}}}$. If $C$ is a concept name, then
  acyclicity of $\Omc$ implies that $A \neq C$. Moreover,
  $C\not\in L_{A \sqsubseteq C}$, since trivially $\Omc \models C\sqsubseteq C$.
  Hence $a\not\in C^{\Imc_{L_{A \sqsubseteq C}}}$. If $C=\exists r.D$, observe
  that the construction of $\dual{\Sigma}{C}$ guarantees that the point $a$ in
  $\Imc$ has only outgoing roles. Since $a$ has exactly the same roles in
  $\Imc_{L_{A \sqsubseteq C}}$ as in $\Imc$, the only difference between $a$ in
  $\Imc$ and $a$ in $\Imc_{L_{A \sqsubseteq C}}$ is which concept names it
  satisfies, and since $C$ does not contain any concept names at the top-level,
  this implies $a \in C^{\Imc_{L_{A \sqsubseteq C}}}$ if and only if
  $a \in C^\Imc$. As $(\Imc,a)\in\dual{\Sigma}{C}$, we have $a\notin C^\Imc$.
  Hence also $a\notin C^{\Imc_{L_{A \sqsubseteq C}}}$. Thus
  $(\Imc_{L_{A \sqsubseteq C}},a)\not\models^p A\sqsubseteq C$, which entails
  $(\Imc_{L_{A \sqsubseteq C}},a)\not\models^p \Omc$. Therefore $\Omc$ fits
  $(P,N)$.

  We next show the following claim.

  \medskip\noindent\textbf{Claim.} Let $A\sqsubseteq C\in\Omc$ with
  $\dual{\Sigma}{C}=\{(\Imc,a)\}$, let $B$ be a concept name with
  $B \in L_{A \sqsubseteq C}$, and let $D$ be a concept name or of the form
  $\exists r.E$ with $\sig{D} \subseteq \Sigma$. If $\Omc\models B\sqsubseteq D$
  and $a\not\in D^{\Imc_{L_{A \sqsubseteq C}}}$, then $B=A$ and
  $\Omc \models D\sqsubseteq C$. Moreover, if $D$ is of the form $\exists r. E$,
  then $\models D \sqsubseteq C$.

  \medskip \noindent\textbf{Proof of the Claim.} Set
  $L \coloneq L_{A\sqsubseteq C}$ and assume that $\Omc \models B \sqsubseteq D$
  and $a \not\in D^{\Imc_L}$.

  Assume that $D$ is a concept name. Since $B\in L$ implies
  $\Omc \models A \sqsubseteq B$, we obtain $\Omc \models A \sqsubseteq D$. As
  $a \not\in D^{\Imc_L}$ implies $D \not\in L$, and since $A\in L$ gives
  $D \neq A$, the definition of $L$ yields $\Omc \models D \sqsubseteq C$. It
  remains to show $B=A$. $\Omc \models D \sqsubseteq C$ entails
  $\Omc \models B \sqsubseteq C$. If $B\neq A$, then this contradicts $B\in L$.
  Thus $B=A$.

  Now suppose $D =\exists r. E$. By the construction of $\dual{\Sigma}{C}$, the
  distinguished point $a$ has no incoming role edges. Consequently, for every
  concept of the form $\exists r.F$ and every $L\subseteq\NC$,
  $a\in(\exists r.F)^{\Imc_L}$ if and only if $a\in(\exists r.F)^\Imc$. Since
  $a\notin D^\Imc$, Lemma~\ref{lem: simulation and canonical model} and the
  defining property of $\dual{\Sigma}{C}=\{(\Imc,a)\}$ yield
  $(\Imc_C,a_C)\preceq_\EL(\Imc_D,a_D)$, and thus $\models D\sqsubseteq C$. It
  remains to show that $B = A$. Assume to the contrary that $B\neq A$. Then
  $B\in L$ implies $\Omc\not\models B\sqsubseteq C$, contradicting
  $\Omc\models B\sqsubseteq D$ and $\models D\sqsubseteq C$. Hence $B=A$. This
  proves the claim.\hfill$\dashv$

  \medskip

  Now let $\Omc'$ be a primitive $\EL$ ontology such that
  $\sig{\Omc'}\subseteq\Sigma$ and $\Omc'$ fits $(P,N)$. Without loss of
  generality we may assume that $\Omc'$ contains only concept inclusions
  $A \sqsubseteq C$ such that $C$ is a concept name or of the form
  $\exists r. D$. That $C$ is not a conjunction follows as for $\Omc$, and
  $C \neq \top$ may be assumed since removing tautologies preserves $\models^p$
  for every pointed interpretation.

  We first show that $\Omc\models\Omc'$. Let $A\sqsubseteq C\in\Omc'$. Since
  $(\Imc^p_{A,\Omc},a_{A,\Omc})\in P$, $a_{A,\Omc}\in A^{\Imc^p_{A,\Omc}}$, and
  $\Omc'$ fits $P$, we have $a_{A,\Omc}\in C^{\Imc^p_{A,\Omc}}$. By the
  point-universal property, $\Omc\models^p A\sqsubseteq C$. To see that this
  implies $\Omc\models A\sqsubseteq C$, let $\Jmc\models\Omc$ and let
  $b\in\Delta^\Jmc$ be arbitrary. Then $(\Jmc,b)\models^p\Omc$, and thus
  $(\Jmc,b)\models^p A\sqsubseteq C$. Hence $\Jmc\models A\sqsubseteq C$.
  Therefore $\Omc\models A\sqsubseteq C$, and consequently $\Omc\models\Omc'$.

  It remains to show that $\Omc'\models\Omc$. Assume otherwise. Since $\Omc$ is
  acyclic, fix an ordering $A_1,\ldots,A_m$ of the concept names in $\Sigma$
  such that, whenever $A_j$ occurs in the right-hand side $E$ of an inclusion
  $A_i\sqsubseteq E\in\Omc$, we have $i<j$. Choose an inclusion
  $A_i\sqsubseteq C\in\Omc$ such that $\Omc'\not\models A_i\sqsubseteq C$ and
  $i$ is maximal with this property. Since every ontology entails
  $A_i \sqsubseteq \top$, we have $C \neq \top$. Thus
  $\dual{\Sigma}{C}=\{(\Imc,a)\}$ for some $(\Imc,a)$. Set
  $L=L_{A_i\sqsubseteq C}$. By construction, $(\Imc_L,a)\in N$. Since $\Omc'$
  fits $N$, there is some $B\sqsubseteq D\in\Omc'$ with
  $(\Imc_L,a)\not\models^p B \sqsubseteq D$. Then $a\in B^{\Imc_L}$ and
  $a\not\in D^{\Imc_L}$, hence $B\in L$. As $\Omc \models \Omc'$, we have
  $\Omc \models B \sqsubseteq D$, and thus, by the claim above, $B = A_i$ and
  $\Omc \models D \sqsubseteq C$. If $D$ is of the form $\exists r.E$, then the
  claim additionally yields $\models D\sqsubseteq C$. Since
  $A_i\sqsubseteq D\in\Omc'$, this implies $\Omc'\models A_i\sqsubseteq C$,
  contradicting the choice of $A_i \sqsubseteq C$.

  Now suppose that $D$ is a concept name. Since $A_i\in L$ and
  $a\notin D^{\Imc_L}$, we have $D\neq A_i$. Moreover,
  $\Omc\models A_i\sqsubseteq D$, so there are concept names
  $A_{j_1},\ldots,A_{j_k}$ with $A_i=A_{j_1}$, $D=A_{j_k}$, and
  $A_{j_\ell}\sqsubseteq A_{j_{\ell+1}}\in\Omc$ for every $\ell<k$. By the
  choice of the ordering, $j_1<\cdots<j_k$. Hence, by setting $j \coloneq j_k$,
  we have $D=A_j$ and $j>i$. Let
  $\Omc'' = \{A_\ell \sqsubseteq E \in \Omc \mid j \leq \ell\}$. We show that
  $\Omc'' \models A_j \sqsubseteq C$. Let $\Jmc\models\Omc''$ and let
  $b\in A_j^\Jmc$. Define an interpretation $\Jmc'$ with
  $\Delta^{\Jmc'} = \Delta^\Jmc$ and all role names interpreted as in $\Jmc$.
  Interpret all concept names outside $\Sigma$ as in $\Jmc$ and set
  $$
    A_k^{\Jmc'}=
    \begin{cases}
      \emptyset & \text{if } k<j,\\
      A_k^\Jmc & \text{if } k\geq j.
    \end{cases}
  $$
  Then $\Jmc'\models\Omc$. Indeed, every inclusion with left-hand side $A_k$ for
  $k<j$ is satisfied vacuously. If $k\geq j$, then the inclusion belongs to
  $\Omc''$, and every concept name occurring in its right-hand side has index
  greater than $k$. Thus, its right-hand side has the same extension in $\Jmc$
  and $\Jmc'$, and the inclusion remains satisfied.

  Moreover, $b\in A_j^{\Jmc'}$. Since $\Omc\models A_j\sqsubseteq C$, it follows
  that $b\in C^{\Jmc'}$. It is easy to verify from the definition of \EL
  simulations that $Z = \{(c,c)\in \Delta^{\Jmc'} \times \Delta^\Jmc\}$ is an
  \EL simulation from $\Jmc'$ to $\Jmc$, and thus
  $(\Jmc',b) \preceq_\EL (\Jmc,b)$. Hence $b\in C^{\Jmc}$. Since $\Jmc$ and $b$
  were arbitrary, $\Omc''\models A_j\sqsubseteq C$.

  By the maximality of $i$, $\Omc'$ entails every inclusion
  $A_k\sqsubseteq E\in\Omc$ with $i < k$, thus specifically
  $\Omc' \models \Omc''$. Since
  $(B \sqsubseteq D) = (A_i \sqsubseteq A_j) \in \Omc'$, this entails
  $\Omc' \models A_i \sqsubseteq C$, contradicting the choice of
  $A_i\sqsubseteq C$. Hence, the assumption was wrong, and therefore
  $\Omc' \models \Omc$.

  \medskip

  It remains to argue the size bound. There is one positive example for every
  concept name in $\Sigma$ and one negative example for every concept inclusion
  in $\Omc$ that is not of the form $A \sqsubseteq \top$. The point-universal
  models, the simulation duals, and the sets $L_{A\sqsubseteq C}$ can all be
  computed in polynomial time. Hence $(P,N)$ can be computed in polynomial time.
\end{proof}

\end{document}